\documentclass[letterpaper]{article}
\usepackage[preprint]{aaai2027}
\usepackage[hyphens]{url}
\usepackage{graphicx}
\usepackage{natbib}
\usepackage{caption}
\usepackage{booktabs}
\usepackage{amsmath,amssymb,amsthm,mathtools}
\newtheorem{theorem}{Theorem}
\newtheorem{proposition}{Proposition}

\newtheorem{corollary}{Corollary}

\newcommand{\TV}{\operatorname{TV}}
\newcommand{\KL}{\operatorname{KL}}
\newcommand{\capc}{\operatorname{cap}}
\newcommand{\cC}{\mathcal C}

\newcommand{\Pa}{\operatorname{pa}}
\newcommand{\bits}{\{0,1\}}
\newcommand{\pos}[1]{[#1]_+}

\title{Finite-Round Theory of Discrete Diffusion:\\Dependency Depth and Space--Time Information Bounds}
\author{Zheng Chen\corresponding, Bin Zheng, Haohao Huang, Anlong Chen}
\affiliations{
  University of Electronic Science and Technology of China\\
  2006 Xiyuan Avenue, West Hi-Tech Zone, Chengdu, Sichuan 611731, China\\
  \{zchen, chenanlong\}@uestc.edu.cn,
  \{bin.zheng, haohaohuang\}@std.uestc.edu.cn
}

\begin{document}
\maketitle

\begin{abstract}
Discrete diffusion language models update many sequence positions per network call, yet it remains unclear when parallel denoising genuinely reduces sequential generation depth. To answer this question, we separate continuous-time horizon, numerical score evaluations, and sequential denoising rounds, characterizing round complexity through two structural quantities: \emph{dependency depth} and \emph{cut capacity}. On the constructive side, when a target distribution admits a layered directed-acyclic factorization with strictly positive conditional probabilities, an explicit coordinate-local continuous-time denoiser refreshes each layer in parallel given its parents, reaching small reverse Kullback--Leibler divergence in rounds linear in dependency depth and logarithmic in sequence length, minimum conditional mass, and target accuracy. On the lower-bound side, for synchronous graph-local samplers initialized from independent noise, cross-cut messages sent near the end of generation arrive too late to influence distant endpoints on both sides. Our \emph{space--time} cut profile theorem proves that local propagation delay and bandwidth-limited information transfer add rather than merely taking their maximum. On trees with an integer edge budget of at least one bit per round, packet pipelining matches this bound for exact replication of a uniform random string and achieves matching scaling for high-entropy decodable broadcast latents with negligible endpoint decoding loss. Specializing the framework to quantized diffusion Transformers relates propagation delay to full-round reachability and bounds cut capacity via cross-cut attention packets and remasking transcripts.
\end{abstract}

\begin{links}
    \noindent\textit{Extended version of the paper accepted at AAAI-27.}
\end{links}

\section{Introduction}

Discrete diffusion language models can revise many tokens in a single forward pass, in contrast to standard autoregressive decoding, which emits one token per call. Building on iterative denoising \citep{SohlDickstein2015,Ho2020}, discrete sequence models now span categorical transitions, continuous-time jump processes, score-ratio estimation, and masked diffusion \citep{Austin2021,Campbell2022,Sun2023,Lou2024,Sahoo2024,Nie2025,Nie2026}, with confidence scheduling and remasking trading network calls against sample quality \citep{Chang2022,Wang2025,Luxembourg2026}. Despite rapid empirical progress, a basic theoretical question remains unsettled: what structural properties of the target distribution and denoising architecture determine how few sequential rounds suffice?

Addressing this question requires separating three notions of step that are often conflated in discrete diffusion. A continuous-time Markov chain (CTMC) evolves over a continuous time horizon during which many coordinate jumps may occur, whereas a numerical solver discretizes that interval using multiple score evaluations. Neither quantity directly counts \emph{sequential rounds}, in which updates that depend on earlier outputs must wait in causal order. Existing convergence guarantees primarily control discretization and score-estimation errors along a prescribed reverse trajectory \citep{Campbell2022,Zhang2025,Pham2025,Liang2025a,Liang2025b,Huang2025}, leaving open how many sequential rounds an implemented architecture needs to create long-range dependence from product noise.

Let $p$ be a target distribution on sequences of length $d$ over an alphabet of size $S$. We show that finite-round complexity is governed by the interplay between two complementary quantities. Given a directed acyclic graph (DAG) factorization of $p$, its \emph{dependency depth} is the minimum number of topological layers needed to place every parent before its children, allowing all coordinates within a layer to refresh in parallel. Across a partition of sequence positions, the \emph{cut capacity} measures the largest single-round increase in mutual information that a complete round---including score evaluation, scheduling, and token updates---can create. Throughout, information is measured in nats, with $\log$ denoting the natural logarithm.

\paragraph{Contributions.}
\begin{itemize}
\item \textbf{Layered denoising upper bounds.} If $p$ factors over a DAG of dependency depth $h$ and maximum indegree $k$ with minimum conditional probability $\alpha>0$, an explicit coordinate-local denoiser reaches reverse Kullback--Leibler (KL) divergence at most $\varepsilon$ in $O(h[1+\pos{\log(d/(\alpha\varepsilon))}])$ bounded-rate rounds using $O(dS^{k+1})$ conditional-rate entries (Theorem~\ref{thm:layered}), with quantitative robustness to learned conditionals (Theorem~\ref{thm:robust}).
\item \textbf{Space--time cut profiles.} Across any cut $C=(A,\bar A)$ separating endpoints $u\in A$ and $v\in\bar A$, the clearance $r_C(u,v)$ counts the final rounds in which cross-cut signals arrive too late to reach both endpoints. Given per-round capacity budget $B_C>0$ and endpoint mutual information $J_{p,\delta}(u,v)>0$ required at total variation (TV) tolerance $\delta$, any independently initialized synchronous graph-local sampler satisfies $J_{p,\delta}(u,v)\le(N-r_C(u,v))B_C$ (Theorem~\ref{thm:profile}), with block-endpoint and quantized-Transformer extensions (Corollary~\ref{cor:sparse}).
\item \textbf{Tight depth--bandwidth laws on trees.} Replicating a uniform $m$-bit string across a tree of radius $R$ has graph-aligned dependency depth $R+1$. Under a common edge budget $B=b\log2$ nats per round with integer $b\ge1$, packet pipelining matches the exact-sampling lower bound and yields $\Theta(R+m/B)$ complexity (Theorem~\ref{thm:joint}), extending to $\Theta(R+H(Z)/B)$ under exact sampling for high-entropy broadcast latents $Z$ with negligible endpoint decoding loss (Theorem~\ref{thm:latent}).
\end{itemize}

Table~\ref{tab:summary} organizes our bounds by operating regime: the upper bounds construct bounded-rate CTMC schedules, Theorem~\ref{thm:capacity-lb} constrains general capacity-limited round kernels from cut-independent initialization, and Theorems~\ref{thm:profile}--\ref{thm:latent} analyze synchronous graph-local protocols from independent vertex states, attaining matching upper and lower bounds on trees within a common communication model.

\begin{table}[t]
\centering
\small
\begin{tabular*}{\columnwidth}{@{\extracolsep{\fill}}lll@{}}
\toprule
Target / model regime & Round complexity & Result \\
\midrule
Product target, mass $\alpha$ & $O(1+\pos{\log\frac{d}{\alpha\varepsilon}})$ & Prop.~\ref{prop:product} \\
DAG depth $h$, mass $\alpha$ & $O(h[1+\pos{\log\frac{d}{\alpha\varepsilon}}])$ & Thm.~\ref{thm:layered} \\
Copy/Dyck, capacity $B$ & $\Omega(d/B)$ & Thm.~\ref{thm:capacity-lb} \\
General cut profile & $\Omega(r_C+J_{p,\delta}/B_C)$ & Thm.~\ref{thm:profile} \\
Tree radius $R$, payload $m$ & $\Theta(R+m/B)$ & Thm.~\ref{thm:joint} \\
Tree radius $R$, latent $Z$ & $\Theta(R+H(Z)/B)$ & Thm.~\ref{thm:latent} \\
\bottomrule
\end{tabular*}
\caption{Summary of finite-round bounds. Rows 1--2 bound bounded-rate CTMC rounds at reverse-KL tolerance $\varepsilon>0$. Copy/Dyck and tree-copy bounds hold at fixed TV error $\delta<1/4$ for large payloads, while the general profile assumes $J_{p,\delta},B_C>0$. Both tree upper bounds assume $B\ge\log2$; the broadcast-latent rate holds for exact sampling when $H(Z)=\Theta(\log K)$ over $K$ latent states and endpoint decoding loss is $o(H(Z))$.}
\label{tab:summary}
\end{table}

\section{Model and Three Notions of Step}

Let $[S]=\{1,\ldots,S\}$, $\Omega=[S]^d$, and $\pos{x}=\max\{x,0\}$. Writing $x^{i\to a}$ for the sequence obtained by replacing $x_i$ with $a$, a coordinate-local reverse-rate phase is a CTMC on $\Omega$ with generator
\begin{equation}
L_t(x,x^{i\to a})=r_t(x,i,a)\ge0,\qquad a\ne x_i,
\label{eq:local-generator}
\end{equation}
and zero rate between states differing in two or more coordinates. Under coordinate-resampling corruption, parameterized reverse rates take the form
\begin{equation}
r_t(x,i,a)=\frac{\lambda_i(t)}{S-1}\exp\{\widehat s_t(x,i,a)\},
\label{eq:learned-rate}
\end{equation}
where $\lambda_i(t)$ is the base resampling rate at coordinate $i$ and $\widehat s_t(x,i,a)$ is the learned substitution logit. Up to a context-dependent logit shift, Eq.~\eqref{eq:learned-rate} represents any strictly positive coordinate-local rate table, with zero rates recovered as limits, without requiring $\widehat s_t$ to integrate to a fixed forward marginal.

We call an interval governed by a single rate rule a \emph{phase}, and its continuous duration the \emph{horizon}. A \emph{bounded-rate round} executes a phase of duration at most one whose total per-coordinate refresh rate is at most one, so a duration-$T$ phase partitions into $\lceil T\rceil$ bounded-rate rounds. In our heat-bath schedule, the closed-form transition kernel in Eq.~\eqref{eq:mixture} requires just one parallel evaluation of the active conditionals per bounded-rate round, without numerical substeps; analogously, a Transformer round in Corollary~\ref{cor:sparse} comprises one score-network call followed by its token update. Round complexity thus isolates sequential critical-path depth, complementary to the per-round arithmetic or solver cost of a specific implementation.

For a target class $\mathcal P_d$, product-noise initialization $\mu_0=\prod_{i=1}^d\mu_{0,i}$, and tolerance $\varepsilon$, let $\cC_{\rm round}(\mathcal P_d,\varepsilon)$ denote the minimum number of bounded-rate rounds needed to produce a distribution $q$ satisfying $\TV(q,p)\le\varepsilon$ for every $p\in\mathcal P_d$, writing $\cC_{\rm round}(p,\varepsilon):=\cC_{\rm round}(\{p\},\varepsilon)$ for a single target. When $p$ has full support, we establish stronger guarantees directly in reverse KL divergence $\KL(q\Vert p)$.

\paragraph{Round models and regimes.}
Meaningful round complexity requires controlling both continuous time and cross-coordinate communication: an unbounded continuous phase drives any irreducible chain toward stationarity, while an unrestricted kernel $K(x,\cdot)=p$ samples any target in one step. Every bounded-rate CTMC round induces a concrete Markov kernel, so cut-capacity lower bounds apply whenever that induced kernel satisfies the cut budget. Adding synchronous graph locality yields the space--time profile of Theorem~\ref{thm:profile}, and on trees both upper and lower bounds meet within this common communication model (Theorems~\ref{thm:joint}--\ref{thm:latent}).

\paragraph{Metrics and support.}
On full-support targets, reverse KL obeys a conditional chain rule---reducing to parent conditionals when $q$ shares $p$'s DAG factorization---and controls TV via Pinsker's inequality, $\TV(q,p)\le\sqrt{\KL(q\Vert p)/2}$. For distributions supported on constrained sets such as exact copies or balanced brackets, TV distance remains finite and $\TV(q,p)\le\delta$ bounds the expectation gap of every $[0,1]$-valued sequence statistic---including exact-match and validity indicators---by at most $\delta$.

\paragraph{Exact scores and programmed rates.}
An exact discrete score satisfies antisymmetry and zero circulation around every cycle of the Hamming graph, a characterization proved alongside an exact-reversal horizon baseline in the supplement. Rather than restricting to exact reversals of a fixed corruption process, our upper bounds construct valid rate schedules directly within the parameterized family of Eq.~\eqref{eq:learned-rate}.

\section{Dependency Depth Gives Constructive Upper Bounds}

Let $G$ be a DAG on $[d]$. A distribution $p$ is \emph{$G$-factorized} if
\begin{equation}
p(x)=\prod_{i=1}^d p_i(x_i\mid x_{\Pa(i)}).
\label{eq:bn}
\end{equation}
Partition $[d]$ into topological layers $V_1,\ldots,V_h$ such that all parents of vertices in $V_\ell$ lie in $\bigcup_{j<\ell}V_j$; the minimum such $h$ is the \emph{dependency depth}. Assuming full support, set
\[
\alpha=\min_{i,z,a}p_i(a\mid z)>0.
\]
During phase $\ell$, only coordinates $i\in V_\ell$ evolve, independently conditional on earlier layers, under the heat-bath rates
\begin{equation}
L_\ell(x,x^{i\to a})=p_i(a\mid x_{\Pa(i)}),\qquad a\ne x_i,
\label{eq:layer-rate}
\end{equation}
which Eq.~\eqref{eq:learned-rate} realizes on $V_\ell$ by setting $\lambda_i=S-1$ and $\widehat s_t(x,i,a)=\log p_i(a\mid x_{\Pa(i)})$.

\begin{theorem}[Layered denoising upper bound]
\label{thm:layered}
Let $p$ satisfy Eq.~\eqref{eq:bn} with dependency depth $h$ and minimum conditional mass $\alpha$. Starting from any product distribution $\mu_0$, running each layer phase for duration
\[
T\ge\frac12\pos{\log\frac{d}{\alpha\varepsilon}}
\]
produces a distribution $q$ satisfying $\KL(q\Vert p)\le\varepsilon$, and hence
\[
\cC_{\rm round}(p,\sqrt{\varepsilon/2})
\le h\left\lceil\frac12\pos{\log\frac{d}{\alpha\varepsilon}}\right\rceil.
\]
If $G$ has maximum indegree $k$, tabulating the conditional rates uses at most $O(dS^{k+1})$ entries.
\end{theorem}

\paragraph{Proof sketch.}
Conditional on a fixed parent configuration, an active coordinate $i$ with target conditional $\pi$ obeys $\dot\mu_t=\pi-\mu_t$ from $\mu_{0,i}$, yielding the exact mixture
\begin{equation}
\mu_T=(1-\eta)\pi+\eta\mu_{0,i},\qquad \eta=e^{-T},
\label{eq:mixture}
\end{equation}
and $\KL(\mu_T\Vert\pi)\le\chi^2(\mu_T\Vert\pi)\le\eta^2/\alpha$ since $\min_a\pi(a)\ge\alpha$. Because earlier phases never read unprocessed layers, coordinates in $V_\ell$ retain their independent product marginals before phase $\ell$, refresh via conditionally independent clocks and draws given earlier layers, and remain untouched thereafter. Summing the $d$ conditional KL terms in topological order gives $\KL(q\Vert p)\le d e^{-2T}/\alpha$, while each node stores an $S$-vector for at most $S^k$ parent contexts (full induction in the supplement).

Theorem~\ref{thm:layered} cleanly separates sequential depth from representation size: depth $h$ governs the number of phases, whereas maximum indegree $k$ governs table complexity. For example, a length-$d$ Markov chain has depth $d$ yet requires only $O(dS^2)$ entries because $k=1$, whereas a two-layer graph with a high-indegree hub has small depth alongside large conditional tables.

\subsection{Robustness to learned conditionals}

In practice, exact conditionals are replaced by normalized model predictions $\widehat p_i(\cdot\mid z)$. Controlling multiplicative rate accuracy uniformly across parent contexts corresponds to the log-ratio bound
\begin{equation}
\left|\log\frac{\widehat p_i(a\mid z)}{p_i(a\mid z)}\right|\le\rho
\quad\text{for all }(i,z,a).
\label{eq:ratio-error}
\end{equation}

\begin{theorem}[Learned-rate robustness]
\label{thm:robust}
Under the setting of Theorem~\ref{thm:layered}, replacing each $p_i$ in Eq.~\eqref{eq:layer-rate} by $\widehat p_i$ satisfying Eq.~\eqref{eq:ratio-error} and running each layer for duration $T\ge0$ yields
\begin{equation}
\KL(q\Vert p)\le d\rho+d e^{-T}\log(1/\alpha).
\label{eq:robust-bound}
\end{equation}
Consequently, $\rho\le\varepsilon/(2d)$ and $T\ge\pos{\log(2d\log(1/\alpha)/\varepsilon)}$ achieve $\KL(q\Vert p)\le\varepsilon$ in $h\lceil T\rceil$ bounded-rate rounds.
\end{theorem}

Equation~\eqref{eq:robust-bound} separates the accumulated conditional rate error $d\rho$ from the finite-horizon relaxation term $d e^{-T}\log(1/\alpha)$.

\paragraph{Proof sketch.}
With $\mu_T=(1-\eta)\widehat p_i+\eta\mu_{0,i}$, convexity of KL divergence in its first argument gives
\begin{align*}
\KL(\mu_T\Vert p_i)
&\le(1-\eta)\KL(\widehat p_i\Vert p_i)+\eta\KL(\mu_{0,i}\Vert p_i)\\
&\le\rho+\eta\log(1/\alpha),
\end{align*}
and summing via the topological chain rule establishes Eq.~\eqref{eq:robust-bound}; when $\rho=0$, Theorem~\ref{thm:layered} recovers the sharper $e^{-2T}/\alpha$ contraction. Moreover, if a network predicts logits $g_i(a,z)$ satisfying $|g_i(a,z)-\log p_i(a\mid z)-c_i(z)|\le\xi$ up to a context offset $c_i(z)$, softmax normalization implies Eq.~\eqref{eq:ratio-error} with $\rho\le2\xi$, providing a concrete logit-accuracy interface.

\begin{proposition}[Parallel product denoising]
\label{prop:product}
If $p(x)=\prod_{i=1}^d p_i(x_i)$ with $\min_{i,a}p_i(a)\ge\alpha$, a single parallel phase satisfies
\[
\KL(q_T\Vert p)\le d e^{-2T}/\alpha,
\]
so $O(1+\pos{\log(d/(\alpha\varepsilon))})$ bounded-rate rounds suffice.
\end{proposition}

\begin{corollary}[Finite-state universality]
\label{cor:universal}
Every full-support law $p$ on $[S]^d$ admits a chain-rule DAG of depth at most $d$, so Theorem~\ref{thm:layered} yields $O(d[1+\pos{\log(d/(\alpha\varepsilon))}])$ rounds. For an arbitrary target $p$, smoothing with the uniform distribution $\nu$ on $[S]^d$ via $p^\delta=(1-\delta)p+\delta\nu$ ($0<\delta\le1$) gives $\TV(p^\delta,p)\le\delta$ and conditional masses at least $\delta S^{-d}$, with chain-rule tables of size $O(dS^d)$.
\end{corollary}

\paragraph{Examples and graph alignment.}
Dependency depth need not follow left-to-right token order: product laws have depth $1$, a single broadcast root with conditionally independent leaves has depth $2$, and balanced latent hierarchies have depth $O(\log d)$ \citep{Pearl1988,KollerFriedman2009}. Introducing auxiliary latents can reduce factorization depth at the cost of expanded state and learning complexity; in our lower bounds below, any internal latent state or persistent memory is charged directly to cut capacity. Relative to an undirected communication graph $H$, we define the \emph{$H$-aligned dependency depth} $\operatorname{dep}_H(p)$ as the minimum depth of a DAG factorization of $p$ whose edges are orientations of edges in $H$ (or $\infty$ if none exists), characterized on trees in Theorem~\ref{thm:joint}.

\section{Cut Capacity Gives Round Lower Bounds}

Coordinate-wise sample-path updates do not by themselves limit information flow, since a global self-attention network can coordinate distant substitutions within one call \citep{Vaswani2017}. Meaningful lower bounds must therefore constrain the complete round kernel.

Fix a nontrivial partition $[d]=A\sqcup\bar A$ ($\bar A=[d]\setminus A$). For a Markov kernel $K$ on $[S]^A\times[S]^{\bar A}$, define its \emph{cut capacity}
\begin{equation}
\capc_{A:\bar A}(K)=
\sup_\mu\pos{I_{\mu K}(X_A;X_{\bar A})-I_\mu(X_A;X_{\bar A})},
\label{eq:cut-cap}
\end{equation}
taking the supremum over all input distributions $\mu$. A sampler class is \emph{$B$-cut-limited} across $(A,\bar A)$ if every admissible round kernel satisfies $\capc_{A:\bar A}(K)\le B$ nats, accounting for attention, routing, shared randomness, and token updates alike.

\subsection{A calculus for cut capacity}

\begin{proposition}[Capacity calculus]
\label{prop:calculus}
Across a fixed partition $(A,\bar A)$:
\begin{enumerate}
\item $\capc_{A:\bar A}(K_1K_2)\le\capc_{A:\bar A}(K_1)+\capc_{A:\bar A}(K_2)$.
\item If $K=K_A\otimes K_{\bar A}$ acts locally with independent randomness, then $\capc_{A:\bar A}(K)=0$.
\item Revealing an input-independent random index $J$ across the cut before applying $K_J$ has capacity at most $H(J)+\sup_j\capc_{A:\bar A}(K_j)$. For an input-dependent shared transcript $\Pi$ with $h_\Pi=\sup_\mu H_\mu(\Pi)$ followed by $K_\Pi$, capacity is at most $2h_\Pi+\sup_\pi\capc_{A:\bar A}(K_\pi)$, sharpening to $h_\Pi+\sup_\pi\capc_{A:\bar A}(K_\pi)$ when $\Pi$ is one-way.
\end{enumerate}
\end{proposition}

Subadditivity follows by telescoping across the intermediate law, and product kernels vanish by data processing. Conditioning on an input-independent index $J$ costs at most $H(J)$, whereas adjoining a general interactive transcript $\Pi$ to both sides increases mutual information by at most $2H_\mu(\Pi)$ (or $H_\mu(\Pi)$ when $\Pi$ is generated one-way from one side), after which $K_\pi$ contributes at most $\capc_{A:\bar A}(K_\pi)$.

\begin{proposition}[Coordinate locality alone is insufficient]
\label{prop:no-local-lb}
There exists a single synchronous round modifying tokens solely via per-coordinate substitutions that maps independent noise to the exact $m$-bit copy target and has cut capacity $m\log2$.
\end{proposition}

Indeed, projecting $X_A$ coordinatewise onto two designated bit symbols and overwriting both $X_A$ and its partner positions in $X_{\bar A}$ produces identical $m$-bit blocks whose mutual information never exceeds $m\log2$, attained from independent uniform bits.

Concretely, for $d=2m$ partitioned into equal halves $A$ and $\bar A$, define the \emph{copy target} on two designated bit symbols:
\begin{equation}
Z\sim\operatorname{Unif}(\bits^m),\qquad X_A=Z,\quad X_{\bar A}=Z.
\label{eq:copy}
\end{equation}
Although Eq.~\eqref{eq:copy} has DAG depth two---each coordinate in $\bar A$ copies its partner root in $A$---exact sampling from cut-independent noise creates $m\log2$ nats across $(A,\bar A)$ and thus requires at least $m\log2/B$ rounds under per-round budget $B>0$. Write $h_2(t)=-t\log t-(1-t)\log(1-t)$ ($0\log0=0$) for binary entropy in nats.

\begin{theorem}[Capacity-limited round lower bound]
\label{thm:capacity-lb}
Let $q_0$ be independent across $(A,\bar A)$ and $q_N=q_0K_1\cdots K_N$ with $\capc_{A:\bar A}(K_t)\le B$ ($B>0$). If $p$ is the copy target in Eq.~\eqref{eq:copy} and $\TV(q_N,p)\le\delta<1/2$, then
\begin{equation}
N\ge
\frac{m\log2-4\delta m\log2-3h_2(\delta)}{B}.
\label{eq:quant-lb}
\end{equation}
Hence $N=\Omega(d/B)$ for any fixed $\delta<1/4$. The identical bound holds for the uniform distribution over the two-type balanced-bracket witness
\[
\{\ell_{z_1}\cdots\ell_{z_m}r_{z_m}\cdots r_{z_1}:z\in\bits^m\}.
\]
\end{theorem}

\paragraph{Proof sketch.}
Projecting each coordinate locally onto the two target bit symbols preserves $p$, contracts TV distance, and cannot increase mutual information. Applying Fannes--Audenaert continuity \citep{Fannes1973,Audenaert2007} to the $2^m$-state marginals and $2^{2m}$-state joint law yields $I_{q_N}(X_A;X_{\bar A})\ge m\log2-4\delta m\log2-3h_2(\delta)$, while telescoping Eq.~\eqref{eq:cut-cap} from $I_{q_0}=0$ gives $I_{q_N}(X_A;X_{\bar A})\le NB$. Reversing and relabeling $\bar A$ reduces the bracket witness to copy.

Because Theorem~\ref{thm:capacity-lb} constrains the full round kernel, Eq.~\eqref{eq:quant-lb} covers absorbing, remasking, and non-monotone schedules alike. With $m=d/2$, the leading numerator coefficient approaches $(\log2)/2$ as $\delta\to0$; initial cross-cut mutual information $I_0$ subtracts $I_0$ from the numerator, and $\KL(q_N\Vert p)\le2\delta^2$ implies the same bound by Pinsker's inequality.

\section{From Abstract Capacity to Architectures}

Standard communication primitives translate directly into explicit cut-capacity budgets \citep{KushilevitzNisan1997}.

\begin{theorem}[Message and locality instantiations]
\label{thm:instantiation}
Fix a partition $(A,\bar A)$ of $[d]$.
\begin{enumerate}
\item If side $A$ transmits a message $M$ taking at most $2^b$ values to $\bar A$, after which both sides update from local state, $M$, and independent private randomness, then $\capc_{A:\bar A}(K)\le b\log2$.
\item Let $U\subseteq A$ and $W\subseteq\bar A$ be boundary subsets of size at most $w$ whose pre-round tokens the opposite side reads. If $X_A'$ depends only on $(X_A,X_W)$ and $X_{\bar A}'$ only on $(X_{\bar A},X_U)$ with conditionally independent private randomness, then
\[
\capc_{A:\bar A}(K)\le\sup_\mu \{H_\mu(X_U)+H_\mu(X_W)\}\le2w\log S.
\]
Augmenting the round with an input-dependent shared $b$-bit transcript adds at most $2b\log2$ (or $b\log2$ for a one-way transcript or input-independent public index).
\end{enumerate}
\end{theorem}

\paragraph{Proof idea.}
Under one-way messaging, the Markov chain $M-X_A-X_{\bar A}$ and data processing imply
\[
I(X_A';X_{\bar A}')\le I(X_A,M;X_{\bar A},M)
\le I(X_A;X_{\bar A})+H(M).
\]
For boundary reads, data processing bounds output mutual information by $I(X_A,X_W;X_{\bar A},X_U)$, exceeding $I(X_A;X_{\bar A})$ by at most $H(X_W)+H(X_U)\le2w\log S$. Applying Proposition~\ref{prop:calculus} to the enlarged local states $(X_A,X_W)$ and $(X_{\bar A},X_U)$ accounts for any additional transcript (full details in the supplement).

\begin{corollary}[Synchronous local denoising lower bound]
\label{cor:local}
For the copy and typed-Dyck targets on a path initialized independently across the midpoint cut, one-pass synchronous denoisers of radius $w\ge1$ with independent private randomness require
\[
N=\Omega\!\left(\frac{d}{w\log S}\right)
\]
rounds at fixed $\delta<1/4$; adding an input-dependent $b$-bit shared transcript per round replaces $w\log S$ by $w\log S+b$.
\end{corollary}

Corollary~\ref{cor:local} bounds synchronous radius-$w$ rounds across a single cut, with any shared randomness conditioned on jointly or charged to the transcript; we next combine cut capacity with graph-distance propagation delay.

\section{Space--Time Cut Profiles and Tight Laws}
\label{sec:joint}

Now let $\mathcal H=(V,E)$ be any connected communication graph. Each vertex $v\in V$ maintains a persistent state $Y_v^t\in\mathcal Y_v$ (including its output register $X_v\in\mathcal X_v$, message buffers, and caches), with independent initial states $Y_v^0$ and independent private coins across vertices. A synchronous radius-one round updates $Y_v^{t+1}$ from $(Y_w^t)_{w\in N[v]}$ and $v$'s private coin. Across a vertex cut $C=(A,\bar A)$ whose full-state kernel satisfies $\capc_{A:\bar A}(K_t)\le B_C$ on $\mathcal Y_A\times\mathcal Y_{\bar A}$, define the \emph{clearance} for $u\in A$ and $v\in\bar A$ by
\begin{equation}
r_C(u,v)=\min\{\operatorname{dist}_{\mathcal H}(u,\bar A)-1,
\operatorname{dist}_{\mathcal H}(v,A)-1\},
\label{eq:clearance}
\end{equation}
the largest radius keeping backward light cones around $u$ and $v$ strictly inside $A$ and $\bar A$. Writing $M_u=|\mathcal X_u|$ and $M_v=|\mathcal X_v|$ ($M_u,M_v\ge2$), set
\begin{align}
\Delta_\delta(M_u,M_v)
&=\delta\{\log(M_u-1)+\log(M_v-1)\nonumber\\
&\quad+\log(M_uM_v-1)\}+3h_2(\delta),
\label{eq:delta-profile}\\
J_{p,\delta}(u,v)&=I_p(X_u;X_v)-\Delta_\delta(M_u,M_v).
\nonumber
\end{align}
Equations~\eqref{eq:clearance} and \eqref{eq:delta-profile} respectively capture the protected final propagation window and the mutual-information slack permitted at TV distance $\delta$.

\begin{theorem}[Space--time cut profile]
\label{thm:profile}
Suppose an independently initialized synchronous graph-local sampler produces $q_N$ with $\TV(q_N,p)\le\delta<1/2$. For every vertex cut $C=(A,\bar A)$ and endpoints $u\in A,v\in\bar A$ with $J_{p,\delta}(u,v)>0$ and $B_C>0$,
\begin{equation}
N\ge\left\lceil r_C(u,v)+
\frac{J_{p,\delta}(u,v)}{B_C}\right\rceil,
\label{eq:profile}
\end{equation}
and hence $N$ is bounded below by the maximum of Eq.~\eqref{eq:profile} over all such $(C,u,v)$ with $J_{p,\delta}(u,v)>0$ and $B_C>0$.
\end{theorem}

\paragraph{Proof sketch.}
Marginal TV contraction and entropy continuity ensure $I_{q_N}(X_u^N;X_v^N)\ge J_{p,\delta}(u,v)>0$. This immediately forces $N>r_C(u,v)$, because otherwise the radius-$N$ backward source balls around $u$ and $v$ lie in disjoint sets $A$ and $\bar A$, leaving $X_u^N$ and $X_v^N$ independent. Truncating the run at round $T=N-r_C(u,v)\ge1$, the remaining $r_C(u,v)$ rounds depend only on radius-$r_C(u,v)$ neighborhoods of $u$ and $v$, which stay strictly inside $A$ and $\bar A$. Consequently, $X_u^N$ and $X_v^N$ are separate local randomized functions of $Y_A^T$ and $Y_{\bar A}^T$. Data processing and capacity telescoping over only the usable window $1,\ldots,T$ give
\[
J_{p,\delta}(u,v)\le I(Y_A^T;Y_{\bar A}^T)\le TB_C,
\]
showing that messages crossing $C$ during the final $r_C(u,v)$ rounds arrive too late to reach both endpoints, so propagation delay and transfer time add. Under correlated initialization $I(Y_A^0;Y_{\bar A}^0)\le I_0(C)<J_{p,\delta}(u,v)$, telescoping replaces $J_{p,\delta}(u,v)$ by $J_{p,\delta}(u,v)-I_0(C)$.

\paragraph{From single tokens to blocks.}
Whereas two individual tokens share at most $\log S$ nats, multi-token blocks can carry large shared payloads. Fix nonempty subsets $U\subseteq A$ and $W\subseteq\bar A$ with product alphabet sizes $M_U,M_W\ge2$, and define their block clearance via set distances:
\[
r_C(U,W)=\min\{\operatorname{dist}_{\mathcal H}(U,\bar A),\,
          \operatorname{dist}_{\mathcal H}(W,A)\}-1.
\]
Put $J_{p,\delta}(U,W)=I_p(X_U;X_W)-\Delta_\delta(M_U,M_W)$. Whenever $J_{p,\delta}(U,W)>0$ and $B_C>0$, the backward cones of $U$ and $W$ over the final $r_C(U,W)$ rounds remain inside $A$ and $\bar A$, yielding $J_{p,\delta}(U,W)\le(N-r_C(U,W))B_C$ and thus
\[
N\ge\left\lceil r_C(U,W)+\frac{J_{p,\delta}(U,W)}{B_C}\right\rceil.
\]
In particular, exact replication of a uniform $m$-bit string across $U$ and $W$ gives $J_{p,0}(U,W)=m\log2$, trading larger block payload against shorter distance to the cut.

\subsection{A tight tree law}

Specialize $\mathcal H$ to a tree $\mathcal T=(V,E)$ on $|V|\ge2$ vertices of radius $R=\operatorname{rad}(\mathcal T)$, where each vertex starts with an independent uniform $m$-bit register, independent local state, and private coins, and every edge-cut kernel has capacity at most $B$ nats per round. Consider the replicated-register target
\begin{equation}
Z\sim\operatorname{Unif}(\bits^m),\qquad X_v=Z\quad(v\in V).
\label{eq:tree-copy}
\end{equation}
Orienting $\mathcal T$ outward from a center gives a DAG factorization of depth $h=R+1$; conversely, any $\mathcal T$-aligned factorization must have a unique root because distinct roots would be marginally independent whereas every pair of target registers shares $m\log2$ nats, so $\operatorname{dep}_{\mathcal T}(p)=R+1$. Writing $N^*_{\mathcal T,m}(\delta,B)$ for the minimum rounds needed to reach TV error $\delta$, set $c_\delta(m)=(1-4\delta)m\log2-3h_2(\delta)$.

\begin{theorem}[Joint depth--bandwidth law]
\label{thm:joint}
Assume $B\ge\log2$, $\delta<1/4$, and $c_\delta(m)>0$. With $b=\lfloor B/\log2\rfloor$,
\begin{equation}
\left\lceil R-1+\frac{c_\delta(m)}{B}\right\rceil
\le N^*_{\mathcal T,m}(\delta,B)
\le R+\left\lceil\frac mb\right\rceil-1.
\label{eq:joint-law}
\end{equation}
Consequently, for fixed $\delta<1/4$ and sufficiently large $m$,
\[
N^*_{\mathcal T,m}(\delta,B)
=\Theta\!\left(R+\frac{m}{B}\right),
\]
absorbing bit--nat conversion into constants, and the upper bound achieves exact sampling ($\delta=0$).
\end{theorem}

\paragraph{Proof sketch.}
Applying Theorem~\ref{thm:profile} to diameter endpoints across a central tree edge gives $r_C=R-1$, $I_p=m\log2$, and $\Delta_\delta(2^m,2^m)\le4\delta m\log2+3h_2(\delta)$, yielding the lower bound in Eq.~\eqref{eq:joint-law}. Conversely, fix a center vertex whose initial register serves as $Z$, partition $Z$ into $n=\lceil m/b\rceil$ packets of at most $b$ bits (padding only the last), and pipeline one packet per round outward along tree edges: by induction, a vertex at distance $\ell$ from the center receives packet $j$ at the end of round $\ell+j-1$, so all vertices hold all $n$ packets after $R+n-1$ rounds and overwrite their outputs with $Z$, using at most $b\log2\le B$ nats per edge per round (induction in the supplement).

\begin{figure}[tb]
\centering
\includegraphics[width=\columnwidth]{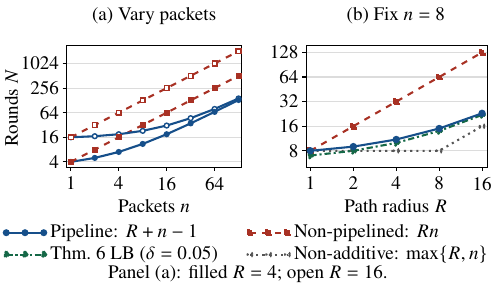}
\caption{Representative slices of the $100$ path-copy configurations ($R\in\{1,2,4,8,16\}$, $m\in\{8,16,32,64,128\}$, $b\in\{1,2,4,8\}$). (a) At $R\in\{4,16\}$, empirical pipeline completion matches the exact bound $R+n-1$ ($n=\lceil m/b\rceil$), avoiding the multiplicative $Rn$ cost of non-pipelined broadcast ($11$ vs.\ $32$ rounds at $R=4,n=8$). (b) Scaling with radius $R$ at $m=32,b=4$ ($n=8$): Theorem~\ref{thm:joint}'s approximate lower bound at $\delta=0.05$ stays within one round of exact pipelining and exceeds $\max\{R,n\}$ for $R\ge4$.}
\label{fig:copy-rounds}
\end{figure}

\paragraph{Path experiment.}
Consider the nine-node path $0,\ldots,8$ of radius $R=4$ centered at node $4$, split between nodes $3$ and $4$. Endpoints $0$ and $8$ lie four and five hops from the opposite side, giving $r_C=3$. When node $4$ broadcasts a uniform $32$-bit register in $b=4$-bit packets ($n=8$ packets, $B_C=4\log2$), exact replication requires $32\log2$ nats at the endpoints, so Theorem~\ref{thm:profile} yields $N\ge3+32/4=11$ rounds. Packet pipelining finishes in $11$ rounds, whereas waiting $R=4$ hops per packet before injecting the next takes $Rn=32$ rounds; both protocols rely solely on local packet buffers without conditional rate tables.

To validate this scaling systematically, we simulated both protocols across all $100$ combinations of $R\in\{1,2,4,8,16\}$, $m\in\{8,16,32,64,128\}$, and $b\in\{1,2,4,8\}$ ($B=b\log2$) over $32$ matched random initializations per configuration (full protocol in the supplement). Every run reproduced the center's register exactly, finishing in $R+n-1$ rounds under pipelining versus $Rn$ without pipelining (Figure~\ref{fig:copy-rounds}); on smaller paths ($R\in\{2,3\}$, $m=2$, $b\in\{1,2\}$), exact enumeration of all $2^{m(2R+1)}$ initial states confirmed $\TV(q_N,p)=0$ at those respective horizons.

\subsection{Decodable broadcast-latent targets}

Additive scaling extends beyond deterministic copies to stochastic local emissions driven by a shared latent $Z\in[K]$ ($K\ge2$) with prior $\pi$:
\begin{equation}
p_{\rm bl}(x_V)=\sum_{z=1}^K\pi(z)\prod_{v\in V}p_v(x_v\mid z).
\label{eq:broadcast-latent}
\end{equation}
Suppose local decoders at diameter endpoints $u,v$ recover $Z$ from $X_u$ and $X_v$ with error probability at most $\eta<1/2$, and set $f_K(\eta)=h_2(\eta)+\eta\log(K-1)$ and
\[
G_{\delta,\eta}=H_\pi(Z)-2f_K(\eta)
-\Delta_\delta(M_u,M_v).
\]

\begin{theorem}[Broadcast-latent law]
\label{thm:latent}
On a radius-$R$ tree in the synchronous model, if $G_{\delta,\eta}>0$ and $B>0$, every $B$-edge-limited sampler achieving TV error $\delta<1/2$ for Eq.~\eqref{eq:broadcast-latent} satisfies
\[
N\ge\left\lceil R-1+\frac{G_{\delta,\eta}}B\right\rceil.
\]
Conversely, when $b=\lfloor B/\log2\rfloor\ge1$, an exact sampler requires at most
\[
N\le R+\left\lceil\frac{\lceil\log_2K\rceil}{b}\right\rceil
\]
rounds. Thus for $b\ge1$ and exact sampling with $H_\pi(Z)=\Theta(\log K)$ and $f_K(\eta)=o(H_\pi(Z))$, optimal round complexity is $\Theta(R+H_\pi(Z)/B)$.
\end{theorem}

\paragraph{Proof sketch.}
Conditional independence given $Z$ together with Fano's inequality \citep{CoverThomas2006} yields
\begin{align*}
I_p(X_u;X_v)
&\ge H_\pi(Z)-H(Z\mid X_u)-H(Z\mid X_v)\\
&\ge H_\pi(Z)-2f_K(\eta),
\end{align*}
and Theorem~\ref{thm:profile} across a central edge gives the lower bound. Conversely, the center draws $Z\sim\pi$ in round one, pipelines its $\lceil\log_2K\rceil$-bit index across the tree, and each vertex samples $X_v\sim p_v(\cdot\mid Z)$ locally upon receiving the final packet (complete proof in the supplement).

\section{Extensions and Scope}

Theorem~\ref{thm:profile} accommodates heterogeneous link capacities by maximizing over cuts with cut-specific budgets $B_C$; on a tree with central diameter separator $e_\circ$, this gives $N\ge\lceil R-1+c_\delta(m)/B_{e_\circ}\rceil$ alongside a pipeline sized to $\min_e\lfloor B_e/\log2\rfloor$. Extensions to correlated priors, approximate shallow factorizations, and common-layering mixtures appear in the supplement.

\begin{corollary}[Quantized sparse-attention diffusion rounds]
\label{cor:sparse}
Fix a token partition $C=(A,\bar A)$, and let one diffusion round execute $L$ score-network blocks followed by a token update. Suppose block $\ell$ exchanges at most $q_{C,\ell}$ cross-cut packets of at most $b$ bits each, global masking, remasking, or routing uses an additional $g_C$-bit transcript, and conditional on the combined transcript both sides complete the round using local state and independent private randomness. Putting
\[
W_C=b\sum_{\ell=1}^L q_{C,\ell}+g_C,
\]
we have $\capc_{A:\bar A}(K_t)\le2W_C\log2$. Under Theorem~\ref{thm:profile} on the full-round reachability graph $\mathcal H$ ($\TV(q_N,p)\le\delta<1/2$), if $W_C>0$ and $J_{p,\delta}(u,v)>0$,
\[
N\ge\left\lceil r_C(u,v)+
\frac{J_{p,\delta}(u,v)}{2W_C\log2}\right\rceil,
\]
where $r_C$ is measured in $\mathcal H$ and the factor $2$ drops for a one-way transcript.
\end{corollary}

Bounding transcript entropy by $W_C\log2$ requires $W_C$ to encode the complete cross-cut transcript, including packet addresses and ordering whenever they are not fixed by the schedule; fixed unmasking schedules have $g_C=0$, whereas adaptive confidence or entropy selection contributes its cross-cut coordination bits.

\paragraph{Computing a round budget.}
Split $[256]=\{1,\ldots,256\}$ into equal halves across four bidirectional attention layers of window radius $8$. One score call reaches $32$ tokens in each direction---and so does the full round under fixed remasking and token-local updates---yielding $r_C(1,256)=\lceil128/32\rceil-1=3$ between the sequence endpoints (whereas boundary tokens $128,129$ have $r_C=0$). Sending keys and values of width $D$ at $b_0$-bit precision ($b=2Db_0$) once per boundary token in fixed order gives $q_{C,\ell}=16$, $g_C=0$, $W_C=64b$, and budget $B_C=128b\log2$ nats per round, tightening directly under narrower windows or lower-bit quantization.

This accounting also clarifies the bottleneck structure of open-weight diffusion language models. Dream-v0-Instruct-7B \citep{DreamConfig2025} and LLaDA-8B-Base \citep{Nie2025} attend globally across the active sequence, and DiffusionGemma \citep{DiffusionGemma2026} across its active denoising canvas (with recurrent logits in persistent state and canvas-wide entropy selection in $g_C$), so contiguous active-region cuts eliminate propagation delay ($r_C=0$) and isolate cross-cut capacity as the governing term. In this regime, the block-endpoint bound scales the shared payload $J_{p,\delta}(U,W)$ with span length across $U\subseteq A,W\subseteq\bar A$, while key--value width and quantization control the per-round budget (e.g., for Dream-v0-Instruct-7B's four width-$128$ key/value heads, boundary traffic per token per layer drops from $16{,}384$ bits in BF16 to $4{,}096$ bits in INT4). Cut and block selection thus trade propagation clearance against boundary width and shared payload.

\section{Relation to Existing Theory}

\paragraph{Discrete diffusion and language modeling.}
Discrete diffusion spans multinomial and structured transitions, blackout processes, CTMC reversals, and score-entropy objectives \citep{Hoogeboom2021,Austin2021,Campbell2022,Sun2023,Santos2023,Lou2024,Zhao2025,Jeon2025}. Early text diffusion and DiffusionBERT adapted continuous or masked corruption to language \citep{Li2022,He2023}; masked language modeling \citep{Devlin2019} and simplified masked diffusion objectives \citep{Sahoo2024,Shi2024} motivate discrete text models, while scaling studies span continuous-embedding Plaid \citep{Gulrajani2023} alongside masked and instruction-tuned LLaDA variants \citep{Ye2023,Nie2025,Nie2026}, with adaptive scheduling and remasking iteratively refining parallel predictions \citep{Chang2022,Wang2025,Luxembourg2026}.

\paragraph{Convergence and inference complexity.}
In continuous spaces, theory analyzes fast schedules, latent spaces, flow matching, and SDE discretization \citep{Song2019,Song2021,Nichol2021,Song2021DDIM,Rombach2022,Lee2022,Lipman2023,Benton2024}, whereas discrete convergence guarantees bound initialization, score, and discretization error for $\tau$-leaping, Euler, and uniformization samplers \citep{Zhang2025,Pham2025,Liang2025a,Liang2025b,Huang2025} or relate CTMC complexity to effective total correlation \citep{Dmitriev2026}. Those works quantify how accurately a solver tracks a prescribed reverse trajectory, whereas our bounds characterize how many implemented rounds are required to build cross-cut dependence from product noise.

\paragraph{Iterative non-autoregressive and parallel limits.}
Non-autoregressive translation, iterative refinement, mask-predict, and insertion decoders likewise trade sequential steps against conditional independence \citep{Gu2018,Lee2018,Ghazvininejad2019,Stern2019}. Recent masked-diffusion theory shows that sequence-level accuracy can require many more steps than perplexity \citep{Feng2025}, links confidence-decoding rounds to revealed information \citep{Fu2026}, controls parallel unmasking error under weak conditional dependence \citep{Ringel2026}, characterizes expected KL divergence under random batch unmasking with exact marginals \citep{ChenCongLi2026}, and simulates depth-$s$ sampling circuits in $s$ rounds using auxiliary chain-of-thought tokens \citep{JiangHaghtalabChen2026}. Complementing schedule and circuit-simulation analyses, Theorem~\ref{thm:profile} fixes the communication topology and full-round cut budget, charging capacity exclusively to the $N-r_C$ rounds whose signals can reach both endpoints.

\paragraph{Graphical and distributed perspectives.}
Theorem~\ref{thm:layered} translates graphical-model ancestral depth \citep{Pearl1988,KollerFriedman2009} into a quantitative bounded-rate denoising schedule, while our lower bounds adapt distributed locality and interactive transcript accounting \citep{Blelloch1990,KushilevitzNisan1997,Peleg2000,Braverman2012} to stochastic sequence generation by charging cross-cut activations and global scheduling to the round kernel.

\section{Conclusion}

DAG depth sets stages in our layered construction while indegree governs table size (Theorems~\ref{thm:layered}--\ref{thm:robust}); conversely, propagation delay and cut transfer add (Theorem~\ref{thm:profile}, Corollary~\ref{cor:sparse}), matching tree pipelining (Theorems~\ref{thm:joint}--\ref{thm:latent}). Open questions include dense-attention cut bounds, joint capacity--solver guarantees, and learning shallow factorizations.

\section*{Acknowledgments}

This work was supported by the Sichuan Provincial Natural Science Foundation Project (No.~2025ZNSFSC0508).

\bibliography{references}

\begin{thebibliography}{57}
\providecommand{\natexlab}[1]{#1}

\bibitem[{Audenaert(2007)}]{Audenaert2007}
Audenaert, K. M.~R. 2007.
\newblock A Sharp Continuity Estimate for the von Neumann Entropy.
\newblock \emph{Journal of Physics A: Mathematical and Theoretical}, 40(28):
  8127--8136.

\bibitem[{Austin et~al.(2021)Austin, Johnson, Ho, Tarlow, and van~den
  Berg}]{Austin2021}
Austin, J.; Johnson, D.~D.; Ho, J.; Tarlow, D.; and van~den Berg, R. 2021.
\newblock Structured Denoising Diffusion Models in Discrete State-Spaces.
\newblock In \emph{Advances in Neural Information Processing Systems},
  volume~34, 17981--17993.

\bibitem[{Benton et~al.(2024)Benton, {De Bortoli}, Doucet, and
  Deligiannidis}]{Benton2024}
Benton, J.; {De Bortoli}, V.; Doucet, A.; and Deligiannidis, G. 2024.
\newblock Nearly $d$-Linear Convergence Bounds for Diffusion Models via
  Stochastic Localization.
\newblock In \emph{ICLR}, 8154--8174.

\bibitem[{Blelloch(1990)}]{Blelloch1990}
Blelloch, G.~E. 1990.
\newblock Prefix Sums and Their Applications.
\newblock Technical Report CMU-CS-90-190, School of Computer Science, Carnegie
  Mellon University.

\bibitem[{Braverman(2012)}]{Braverman2012}
Braverman, M. 2012.
\newblock Interactive Information Complexity.
\newblock In \emph{Proceedings of the 44th Annual ACM Symposium on Theory of
  Computing}, 505--524.

\bibitem[{Campbell et~al.(2022)Campbell, Benton, {De Bortoli}, Rainforth,
  Deligiannidis, and Doucet}]{Campbell2022}
Campbell, A.; Benton, J.; {De Bortoli}, V.; Rainforth, T.; Deligiannidis, G.;
  and Doucet, A. 2022.
\newblock A Continuous Time Framework for Discrete Denoising Models.
\newblock In \emph{Advances in Neural Information Processing Systems},
  volume~35, 28266--28279.

\bibitem[{Chang et~al.(2022)Chang, Zhang, Jiang, Liu, and Freeman}]{Chang2022}
Chang, H.; Zhang, H.; Jiang, L.; Liu, C.; and Freeman, W.~T. 2022.
\newblock {MaskGIT}: Masked Generative Image Transformer.
\newblock In \emph{Proceedings of the IEEE/CVF Conference on Computer Vision
  and Pattern Recognition}, 11315--11325.

\bibitem[{Chen, Cong, and Li(2026)}]{ChenCongLi2026}
Chen, S.; Cong, K.; and Li, J. 2026.
\newblock Optimal Inference Schedules for Masked Diffusion Models.
\newblock In \emph{Proceedings of the 39th Conference on Learning Theory},
  volume 336 of \emph{Proceedings of Machine Learning Research}, 1279--1311.

\bibitem[{Cover and Thomas(2006)}]{CoverThomas2006}
Cover, T.~M.; and Thomas, J.~A. 2006.
\newblock \emph{Elements of Information Theory}.
\newblock Wiley, 2nd edition.

\bibitem[{Devlin et~al.(2019)Devlin, Chang, Lee, and Toutanova}]{Devlin2019}
Devlin, J.; Chang, M.-W.; Lee, K.; and Toutanova, K. 2019.
\newblock {BERT}: Pre-Training of Deep Bidirectional Transformers for Language
  Understanding.
\newblock In \emph{Proceedings of NAACL-HLT}, 4171--4186.

\bibitem[{Dmitriev, Huang, and Wei(2026)}]{Dmitriev2026}
Dmitriev, D.; Huang, Z.; and Wei, Y. 2026.
\newblock Efficient Sampling with Discrete Diffusion Models: Sharp and Adaptive
  Guarantees.
\newblock In \emph{Proceedings of the 39th Conference on Learning Theory},
  volume 336 of \emph{Proceedings of Machine Learning Research}, 2038--2104.

\bibitem[{{Dream Org}(2025)}]{DreamConfig2025}
{Dream Org}. 2025.
\newblock {Dream-v0-Instruct-7B}: Model Configuration.
\newblock Hugging Face.
\newblock
  \url{https://huggingface.co/Dream-org/Dream-v0-Instruct-7B/blob/main/config.json}.

\bibitem[{Fannes(1973)}]{Fannes1973}
Fannes, M. 1973.
\newblock A Continuity Property of the Entropy Density for Spin Lattice
  Systems.
\newblock \emph{Communications in Mathematical Physics}, 31(4): 291--294.

\bibitem[{Feng et~al.(2025)Feng, Geng, Guan, Wu, Wang, and He}]{Feng2025}
Feng, G.; Geng, Y.; Guan, J.; Wu, W.; Wang, L.; and He, D. 2025.
\newblock Theoretical Benefit and Limitation of Diffusion Language Model.
\newblock In \emph{Advances in Neural Information Processing Systems},
  volume~38, 27683--27727.

\bibitem[{Fu et~al.(2026)Fu, Huang, Adams, Wang, Yi, Kamani, Srinivasan, and
  Jiao}]{Fu2026}
Fu, H.; Huang, B.; Adams, V.; Wang, C.; Yi, J.; Kamani, M.~M.; Srinivasan,
  V.~K.; and Jiao, J. 2026.
\newblock From Bits to Rounds: Parallel Decoding with Exploration for Diffusion
  Language Models.
\newblock In \emph{Proceedings of the 43rd International Conference on Machine
  Learning}, volume 306 of \emph{Proceedings of Machine Learning Research},
  31877--31896.

\bibitem[{Ghazvininejad et~al.(2019)Ghazvininejad, Levy, Liu, and
  Zettlemoyer}]{Ghazvininejad2019}
Ghazvininejad, M.; Levy, O.; Liu, Y.; and Zettlemoyer, L. 2019.
\newblock Mask-Predict: Parallel Decoding of Conditional Masked Language
  Models.
\newblock In \emph{Proceedings of EMNLP-IJCNLP}, 6112--6121.

\bibitem[{{Google DeepMind}(2026)}]{DiffusionGemma2026}
{Google DeepMind}. 2026.
\newblock {DiffusionGemma} Model Card.
\newblock Gemma Documentation.
\newblock \url{https://gemma.ai/models/diffusiongemma/model-card/}.

\bibitem[{Gu et~al.(2018)Gu, Bradbury, Xiong, Li, and Socher}]{Gu2018}
Gu, J.; Bradbury, J.; Xiong, C.; Li, V. O.~K.; and Socher, R. 2018.
\newblock Non-Autoregressive Neural Machine Translation.
\newblock In \emph{ICLR}, 5168--5180.

\bibitem[{Gulrajani and Hashimoto(2023)}]{Gulrajani2023}
Gulrajani, I.; and Hashimoto, T.~B. 2023.
\newblock Likelihood-Based Diffusion Language Models.
\newblock In \emph{Advances in Neural Information Processing Systems},
  volume~36, 16693--16715.

\bibitem[{He et~al.(2023)He, Sun, Tang, Wang, Huang, and Qiu}]{He2023}
He, Z.; Sun, T.; Tang, Q.; Wang, K.; Huang, X.; and Qiu, X. 2023.
\newblock Diffusion{BERT}: Improving Generative Masked Language Models with
  Diffusion Models.
\newblock In \emph{Proceedings of the 61st Annual Meeting of the Association
  for Computational Linguistics (Volume 1: Long Papers)}, 4521--4534.

\bibitem[{Ho, Jain, and Abbeel(2020)}]{Ho2020}
Ho, J.; Jain, A.~N.; and Abbeel, P. 2020.
\newblock Denoising Diffusion Probabilistic Models.
\newblock In \emph{Advances in Neural Information Processing Systems},
  volume~33, 6840--6851.

\bibitem[{Hoogeboom et~al.(2021)Hoogeboom, Nielsen, Jaini, Forr{\'e}, and
  Welling}]{Hoogeboom2021}
Hoogeboom, E.; Nielsen, D.; Jaini, P.; Forr{\'e}, P.; and Welling, M. 2021.
\newblock Argmax Flows and Multinomial Diffusion: Learning Categorical
  Distributions.
\newblock In \emph{Advances in Neural Information Processing Systems},
  volume~34, 12454--12465.

\bibitem[{Huang et~al.(2025)Huang, Lin, Jain, Wang, Zou, Ma, and
  Zhang}]{Huang2025}
Huang, X.; Lin, Y.; Jain, N.; Wang, K.; Zou, D.; Ma, Y.; and Zhang, T. 2025.
\newblock On the $\varepsilon$-Free Inference Complexity of Absorbing Discrete
  Diffusion.
\newblock arXiv preprint arXiv:2509.21835.

\bibitem[{Jeon et~al.(2025)Jeon, Shin, Jeon, and No}]{Jeon2025}
Jeon, M.; Shin, S.; Jeon, D.; and No, A. 2025.
\newblock Information-Theoretic Discrete Diffusion.
\newblock In \emph{Advances in Neural Information Processing Systems},
  volume~38, 20913--20939.

\bibitem[{Jiang, Haghtalab, and Chen(2026)}]{JiangHaghtalabChen2026}
Jiang, H.; Haghtalab, N.; and Chen, L. 2026.
\newblock Diffusion Language Models are Provably Optimal Parallel Samplers.
\newblock In \emph{ICLR}, 28189--28203.

\bibitem[{Koller and Friedman(2009)}]{KollerFriedman2009}
Koller, D.; and Friedman, N. 2009.
\newblock \emph{Probabilistic Graphical Models: Principles and Techniques}.
\newblock MIT Press.

\bibitem[{Kushilevitz and Nisan(1997)}]{KushilevitzNisan1997}
Kushilevitz, E.; and Nisan, N. 1997.
\newblock \emph{Communication Complexity}.
\newblock Cambridge University Press.

\bibitem[{Lee, Lu, and Tan(2022)}]{Lee2022}
Lee, H.; Lu, J.; and Tan, Y. 2022.
\newblock Convergence for Score-Based Generative Modeling with Polynomial
  Complexity.
\newblock In \emph{Advances in Neural Information Processing Systems},
  volume~35, 22870--22882.

\bibitem[{Lee, Mansimov, and Cho(2018)}]{Lee2018}
Lee, J.; Mansimov, E.; and Cho, K. 2018.
\newblock Deterministic Non-Autoregressive Neural Sequence Modeling by
  Iterative Refinement.
\newblock In \emph{Proceedings of the 2018 Conference on Empirical Methods in
  Natural Language Processing}, 1173--1182.

\bibitem[{Li et~al.(2022)Li, Thickstun, Gulrajani, Liang, and
  Hashimoto}]{Li2022}
Li, X.~L.; Thickstun, J.; Gulrajani, I.; Liang, P.; and Hashimoto, T.~B. 2022.
\newblock Diffusion-{LM} Improves Controllable Text Generation.
\newblock In \emph{Advances in Neural Information Processing Systems},
  volume~35, 4328--4343.

\bibitem[{Liang et~al.(2025{\natexlab{a}})Liang, Huang, Lai, Shroff, and
  Liang}]{Liang2025a}
Liang, Y.; Huang, R.; Lai, L.; Shroff, N.; and Liang, Y. 2025{\natexlab{a}}.
\newblock Absorb and Converge: Provable Convergence Guarantee for Absorbing
  Discrete Diffusion Models.
\newblock In \emph{Advances in Neural Information Processing Systems},
  volume~38, 23079--23114.

\bibitem[{Liang et~al.(2025{\natexlab{b}})Liang, Liang, Lai, and
  Shroff}]{Liang2025b}
Liang, Y.; Liang, Y.; Lai, L.; and Shroff, N. 2025{\natexlab{b}}.
\newblock Discrete Diffusion Models: Novel Analysis and New Sampler Guarantees.
\newblock In \emph{Advances in Neural Information Processing Systems},
  volume~38, 183461--183498.

\bibitem[{Lipman et~al.(2023)Lipman, Chen, Ben-Hamu, Nickel, and
  Le}]{Lipman2023}
Lipman, Y.; Chen, R. T.~Q.; Ben-Hamu, H.; Nickel, M.; and Le, M. 2023.
\newblock Flow Matching for Generative Modeling.
\newblock In \emph{ICLR}, 22698--22725.

\bibitem[{Lou, Meng, and Ermon(2024)}]{Lou2024}
Lou, A.; Meng, C.; and Ermon, S. 2024.
\newblock Discrete Diffusion Modeling by Estimating the Ratios of the Data
  Distribution.
\newblock In \emph{Proceedings of the 41st International Conference on Machine
  Learning}, volume 235 of \emph{Proceedings of Machine Learning Research},
  32819--32848.

\bibitem[{Luxembourg, Permuter, and Nachmani(2026)}]{Luxembourg2026}
Luxembourg, O.; Permuter, H.~H.; and Nachmani, E. 2026.
\newblock Plan for Speed: Dilated Scheduling for Masked Diffusion Language
  Models.
\newblock In \emph{Proceedings of the 43rd International Conference on Machine
  Learning}, volume 306 of \emph{Proceedings of Machine Learning Research},
  83451--83474.

\bibitem[{Nichol and Dhariwal(2021)}]{Nichol2021}
Nichol, A.~Q.; and Dhariwal, P. 2021.
\newblock Improved Denoising Diffusion Probabilistic Models.
\newblock In \emph{Proceedings of the 38th International Conference on Machine
  Learning}, volume 139 of \emph{Proceedings of Machine Learning Research},
  8162--8171.

\bibitem[{Nie et~al.(2026)Nie, Min, Xu, Huang, Song, Shan, Lin, Zhao, Li, and
  Wen}]{Nie2026}
Nie, S.; Min, Q.; Xu, S.; Huang, Z.; Song, Y.; Shan, Y.; Lin, Y.; Zhao, W.~X.;
  Li, C.; and Wen, J.-R. 2026.
\newblock Improved Large Language Diffusion Models.
\newblock arXiv preprint arXiv:2606.25331.

\bibitem[{Nie et~al.(2025)Nie, Zhu, You, Zhang, Ou, Hu, Zhou, Lin, Wen, and
  Li}]{Nie2025}
Nie, S.; Zhu, F.; You, Z.; Zhang, X.; Ou, J.; Hu, J.; Zhou, J.; Lin, Y.; Wen,
  J.-R.; and Li, C. 2025.
\newblock Large Language Diffusion Models.
\newblock In \emph{Advances in Neural Information Processing Systems},
  volume~38, 56354--56392.

\bibitem[{Pearl(1988)}]{Pearl1988}
Pearl, J. 1988.
\newblock \emph{Probabilistic Reasoning in Intelligent Systems: Networks of
  Plausible Inference}.
\newblock Morgan Kaufmann.

\bibitem[{Peleg(2000)}]{Peleg2000}
Peleg, D. 2000.
\newblock \emph{Distributed Computing: A Locality-Sensitive Approach}.
\newblock Discrete Mathematics and Applications. SIAM.

\bibitem[{Pham et~al.(2025)Pham, Shariatian, Ocello, Conforti, and {Oliviero
  Durmus}}]{Pham2025}
Pham, L.-T.-N.; Shariatian, D.; Ocello, A.; Conforti, G.; and {Oliviero
  Durmus}, A. 2025.
\newblock Discrete Markov Probabilistic Models: An Improved Discrete
  Score-Based Framework with Sharp Convergence Bounds under Minimal
  Assumptions.
\newblock In \emph{Proceedings of the 42nd International Conference on Machine
  Learning}, volume 267 of \emph{Proceedings of Machine Learning Research},
  49195--49258.

\bibitem[{Ringel, Ali, and Romano(2026)}]{Ringel2026}
Ringel, L.; Ali, A.; and Romano, Y. 2026.
\newblock Dependency-Guided Parallel Decoding in Discrete Diffusion Language
  Models.
\newblock In \emph{Advances in Neural Information Processing Systems}.

\bibitem[{Rombach et~al.(2022)Rombach, Blattmann, Lorenz, Esser, and
  Ommer}]{Rombach2022}
Rombach, R.; Blattmann, A.; Lorenz, D.; Esser, P.; and Ommer, B. 2022.
\newblock High-Resolution Image Synthesis with Latent Diffusion Models.
\newblock In \emph{Proceedings of the IEEE/CVF Conference on Computer Vision
  and Pattern Recognition}, 10684--10695.

\bibitem[{Sahoo et~al.(2024)Sahoo, Arriola, Schiff, Gokaslan, Marroquin, Chiu,
  Rush, and Kuleshov}]{Sahoo2024}
Sahoo, S.~S.; Arriola, M.; Schiff, Y.; Gokaslan, A.; Marroquin, E.; Chiu,
  J.~T.; Rush, A.; and Kuleshov, V. 2024.
\newblock Simple and Effective Masked Diffusion Language Models.
\newblock In \emph{Advances in Neural Information Processing Systems},
  volume~37, 130136--130184.

\bibitem[{Santos et~al.(2023)Santos, Fox, Lubbers, and Lin}]{Santos2023}
Santos, J.~E.; Fox, Z.~R.; Lubbers, N.; and Lin, Y.~T. 2023.
\newblock Blackout Diffusion: Generative Diffusion Models in Discrete-State
  Spaces.
\newblock In \emph{Proceedings of the 40th International Conference on Machine
  Learning}, volume 202 of \emph{Proceedings of Machine Learning Research},
  9034--9059.

\bibitem[{Shi et~al.(2024)Shi, Han, Wang, Doucet, and Titsias}]{Shi2024}
Shi, J.; Han, K.; Wang, Z.; Doucet, A.; and Titsias, M.~K. 2024.
\newblock Simplified and Generalized Masked Diffusion for Discrete Data.
\newblock In \emph{Advances in Neural Information Processing Systems},
  volume~37, 103131--103167.

\bibitem[{Sohl-Dickstein et~al.(2015)Sohl-Dickstein, Weiss, Maheswaranathan,
  and Ganguli}]{SohlDickstein2015}
Sohl-Dickstein, J.; Weiss, E.~A.; Maheswaranathan, N.; and Ganguli, S. 2015.
\newblock Deep Unsupervised Learning using Nonequilibrium Thermodynamics.
\newblock In \emph{Proceedings of the 32nd International Conference on Machine
  Learning}, volume~37 of \emph{Proceedings of Machine Learning Research},
  2256--2265.

\bibitem[{Song, Meng, and Ermon(2021)}]{Song2021DDIM}
Song, J.; Meng, C.; and Ermon, S. 2021.
\newblock Denoising Diffusion Implicit Models.
\newblock In \emph{ICLR}, 14205--14224.

\bibitem[{Song and Ermon(2019)}]{Song2019}
Song, Y.; and Ermon, S. 2019.
\newblock Generative Modeling by Estimating Gradients of the Data Distribution.
\newblock In \emph{Advances in Neural Information Processing Systems},
  volume~32, 11918--11930.

\bibitem[{Song et~al.(2021)Song, Sohl-Dickstein, Kingma, Kumar, Ermon, and
  Poole}]{Song2021}
Song, Y.; Sohl-Dickstein, J.; Kingma, D.~P.; Kumar, A.; Ermon, S.; and Poole,
  B. 2021.
\newblock Score-Based Generative Modeling through Stochastic Differential
  Equations.
\newblock In \emph{ICLR}, 240--275.

\bibitem[{Stern et~al.(2019)Stern, Chan, Kiros, and Uszkoreit}]{Stern2019}
Stern, M.; Chan, W.; Kiros, J.; and Uszkoreit, J. 2019.
\newblock Insertion Transformer: Flexible Sequence Generation via Insertion
  Operations.
\newblock In \emph{Proceedings of the 36th International Conference on Machine
  Learning}, volume~97 of \emph{Proceedings of Machine Learning Research},
  5976--5985.

\bibitem[{Sun et~al.(2023)Sun, Yu, Dai, Schuurmans, and Dai}]{Sun2023}
Sun, H.; Yu, L.; Dai, B.; Schuurmans, D.; and Dai, H. 2023.
\newblock Score-Based Continuous-Time Discrete Diffusion Models.
\newblock In \emph{ICLR}, 30767--30782.

\bibitem[{Vaswani et~al.(2017)Vaswani, Shazeer, Parmar, Uszkoreit, Jones,
  Gomez, Kaiser, and Polosukhin}]{Vaswani2017}
Vaswani, A.; Shazeer, N.; Parmar, N.; Uszkoreit, J.; Jones, L.; Gomez, A.~N.;
  Kaiser, {\L}.; and Polosukhin, I. 2017.
\newblock Attention Is All You Need.
\newblock In \emph{Advances in Neural Information Processing Systems},
  volume~30, 5998--6008.

\bibitem[{Wang et~al.(2025)Wang, Schiff, Sahoo, and Kuleshov}]{Wang2025}
Wang, G.; Schiff, Y.; Sahoo, S.~S.; and Kuleshov, V. 2025.
\newblock Remasking Discrete Diffusion Models with Inference-Time Scaling.
\newblock In \emph{Advances in Neural Information Processing Systems},
  volume~38, 163488--163545.

\bibitem[{Ye et~al.(2023)Ye, Zheng, Bao, Qian, and Gu}]{Ye2023}
Ye, J.; Zheng, Z.; Bao, Y.; Qian, L.; and Gu, Q. 2023.
\newblock Diffusion Language Models Can Perform Many Tasks with Scaling and
  Instruction-Finetuning.
\newblock arXiv preprint arXiv:2308.12219.

\bibitem[{Zhang, Chen, and Gu(2025)}]{Zhang2025}
Zhang, Z.; Chen, Z.; and Gu, Q. 2025.
\newblock Convergence of Score-Based Discrete Diffusion Models: A Discrete-Time
  Analysis.
\newblock In \emph{ICLR}, 68676--68701.

\bibitem[{Zhao et~al.(2025)Zhao, Ding, Yu, and Akoglu}]{Zhao2025}
Zhao, L.; Ding, X.; Yu, L.; and Akoglu, L. 2025.
\newblock Unified Discrete Diffusion for Categorical Data.
\newblock \emph{Journal of Machine Learning Research}, 26(215): 1--49.

\end{thebibliography}
\end{document}


\maketitle

\noindent Numbered theorems, propositions, and corollaries match both the numbering and the order of appearance of their counterparts in the main paper, whereas auxiliary results and tables specific to this supplement carry an S prefix. Equation numbers are local to this document.

\section{Notation and Elementary Facts}

All logarithms are natural, so entropies and mutual information are measured in nats. For distributions $q,p$ on a finite state space $\mathcal X$,
\[
\begin{aligned}
\KL(q\Vert p)&=\sum_{x\in\mathcal X} q(x)\log\frac{q(x)}{p(x)},\\
\TV(q,p)&=\frac12\sum_{x\in\mathcal X}|q(x)-p(x)|.
\end{aligned}
\]
The chi-square divergence is
$\chi^2(q\Vert p)=\sum_{x\in\mathcal X}(q(x)-p(x))^2/p(x)$, which satisfies
\begin{equation}
\KL(q\Vert p)\le\chi^2(q\Vert p),\qquad
\TV(q,p)\le\tfrac12\sqrt{\chi^2(q\Vert p)},
\label{eq:basic-div}
\end{equation}
alongside Pinsker's inequality $\TV(q,p)\le\sqrt{\KL(q\Vert p)/2}$.

For an arbitrary joint law $q$ on $(X_1,\ldots,X_d)$ and a full-support target law $p$ with chain-rule conditionals $p_i(x_i\mid x_{<i})$, the reverse-KL chain rule is
\begin{equation}
\begin{aligned}
\KL(q\Vert p)=\sum_{i=1}^d
\mathbb E_{X_{<i}\sim q}
\KL\big(&q(X_i\mid X_{<i})\\
&\Vert p_i(X_i\mid X_{<i})\big).
\end{aligned}
\label{eq:kl-chain}
\end{equation}
When $(1,\ldots,d)$ is a topological ordering of a directed acyclic graph (DAG) $G$ and both $q$ and $p$ factor over $G$, conditioning on $X_{<i}$ reduces to $X_{\Pa(i)}$ in both arguments:
\begin{equation}
\begin{aligned}
\KL(q\Vert p)=\sum_{i=1}^d
\mathbb E_{X_{\Pa(i)}\sim q}
\KL\big(&q_i(\cdot\mid X_{\Pa(i)})\\
&\Vert p_i(\cdot\mid X_{\Pa(i)})\big).
\end{aligned}
\label{eq:kl-dag-chain}
\end{equation}
Binary entropy in nats is written as
$h_2(\delta)=-\delta\log\delta-(1-\delta)\log(1-\delta)$, with $0\log0=0$.

\section{Exact-Score Compatibility}

Let $\mathcal G=(\Omega,E)$ be the undirected Hamming graph on $\Omega=[S]^d$, with each edge represented in both directions, and let $s:E\to\mathbb R$ be a real-valued edge field.

\begin{suppprop}[Cycle characterization]
\label{prop:cycle-app}
There exists a strictly positive probability mass function $\pi$ on $\Omega$ satisfying
\begin{equation}
s(x,y)=\log\frac{\pi(y)}{\pi(x)}
\label{eq:gradient-field}
\end{equation}
for every directed edge $(x,y)\in E$ if and only if:
\begin{enumerate}
\item $s(y,x)=-s(x,y)$ for every neighboring pair $(x,y)\in E$;
\item every directed cycle $C=(x_0,x_1,\ldots,x_k=x_0)$ in $\mathcal G$ has zero circulation, $\sum_{j=0}^{k-1}s(x_j,x_{j+1})=0$.
\end{enumerate}
When such a distribution $\pi$ exists, it is unique after normalization.
\end{suppprop}

\begin{proof}
Necessity of antisymmetry and zero cycle sums follows directly by telescoping Eq.~\eqref{eq:gradient-field} along each edge and cycle. Conversely, fix a reference state $x_\star\in\Omega$, choose a path $x_\star=x_0,\ldots,x_k=x$ for each $x\in\Omega$, and define
\[
F(x)=\sum_{j=0}^{k-1}s(x_j,x_{j+1}).
\]
Traversing one path from $x_\star$ to $x$ forward and another in reverse forms a closed walk whose total circulation vanishes by antisymmetry and the zero-cycle condition, so $F(x)$ does not depend on the chosen path. Appending an edge $(x,y)$ to a path for $x$ gives $F(y)-F(x)=s(x,y)$, and normalizing $\pi(x)=e^{F(x)}/\sum_{z\in\Omega} e^{F(z)}$ recovers Eq.~\eqref{eq:gradient-field}. Any second solution $\widetilde\pi$ has constant log-ratio $\log\widetilde\pi-\log\pi$ on the connected Hamming graph $\mathcal G$, which normalization fixes to zero.
\end{proof}

Arbitrary real-valued substitution logits therefore define valid positive reverse jump rates, whereas Proposition~\ref{prop:cycle-app} characterizes the narrower subclass that arises as exact log-ratios of a single marginal distribution.

\paragraph{Learned-rate parameterization and locality.}
Given any positive base rate $\lambda_i(t)>0$ and strictly positive coordinate-local rate table $r_t(x,i,a)>0$ ($a\ne x_i$), setting
\[
\widehat s_t(x,i,a)=
\log\frac{(S-1)r_t(x,i,a)}{\lambda_i(t)}+c_i(x_{-i},t)
\]
with context shift $c_i(x_{-i},t)=0$ yields $r_t(x,i,a)=\lambda_i(t)e^{\widehat s_t(x,i,a)}/(S-1)$, with zero rates obtained in the limit $\widehat s_t(x,i,a)\to-\infty$ (and arbitrary context shifts absorbed when rates are normalized per coordinate). In particular, the layered heat-bath generator in Eq.~\eqref{eq:app-layer-rate} corresponds to $\lambda_i=S-1$ and $\widehat s_t(x,i,a)=\log p_i(a\mid x_{\Pa(i)})$. Coordinate-local jumps restrict continuous-time sample-path transitions to Hamming neighbors, whereas bounding cross-cut dependence requires constraining how the rate field itself is evaluated across coordinates.

\subsection{An exact-score horizon baseline}

Let $P_t$ be the continuous-time semigroup that refreshes each coordinate independently to a uniform symbol at rate one, and let $\nu$ denote the uniform distribution on $[S]^d$. This chain is reversible with respect to $\nu$ with spectral gap one. Writing $p_t=pP_t$, $R_{T\to0}$ for the exact time-reversal kernel over $[0,T]$, and $q=\nu R_{T\to0}$, Markov contraction gives
\begin{equation}
p_T R_{T\to0}=p,\qquad
\TV(q,p)\le\TV(\nu,p_T).
\label{eq:reverse-tv}
\end{equation}
Setting $f=p/\nu$, reversible $L^2(\nu)$ contraction yields
\[
\chi^2(p_T\Vert\nu)=\|P_Tf-1\|_{L^2(\nu)}^2
\le e^{-2T}\|f-1\|_{L^2(\nu)}^2.
\]
Since $\chi^2(p\Vert\nu)=S^d\sum_xp(x)^2-1\le S^d-1$, Eq.~\eqref{eq:basic-div} gives
\[
\TV(\nu,p_T)\le\frac12e^{-T}\sqrt{S^d-1},
\]
so choosing continuous horizon
\[
T\ge\frac12d\log S+\log\frac1{2\varepsilon}
\]
ensures $\TV(q,p)\le\varepsilon$. This estimate controls the continuous reversal horizon $T$, distinct from the sequential score-network rounds required to implement $R_{T\to0}$.

\subsection{Reverse-rate derivation}

For completeness, suppose a full-support forward marginal $p_t$ evolves under generator $Q_t$. Running time backward from $T$ to $0$ yields off-diagonal reverse rates
\begin{equation}
Q_t^{\leftarrow}(x,y)=Q_t(y,x)\frac{p_t(y)}{p_t(x)},
\label{eq:reverse-rate-app}
\end{equation}
obtained by dividing the infinitesimal forward probability flux $p_t(y)Q_t(y,x)\,dt$ by the receiving marginal $p_t(x)$, with diagonal entries set so each row sums to zero. The finite-time transition kernels satisfy Bayes' rule,
\begin{equation}
p_0(x)P_{0\to T}(x,y)=p_T(y)R_{T\to0}(y,x),
\label{eq:reverse-bayes}
\end{equation}
summing which over $y$ verifies $p_TR_{T\to0}=p_0$ and Eq.~\eqref{eq:reverse-tv}. Beyond fixed-time score compatibility (Proposition~\ref{prop:cycle-app}), exact time reversal couples the marginals $p_t$ across time through the forward Kolmogorov equation.

\section{Layered Denoising Upper Bounds}

Let $G$ be a DAG on $[d]$ partitioned into topological layers $V_1,\ldots,V_h$ such that $\Pa(i)\subseteq\bigcup_{j<\ell}V_j$ for every $i\in V_\ell$, and assume
\begin{equation}
p(x)=\prod_{i=1}^dp_i(x_i\mid x_{\Pa(i)}),\quad
\alpha=\min_{i,z,a}p_i(a\mid z)>0.
\label{eq:dag-factor}
\end{equation}
Starting from any product distribution $\mu_0=\prod_{i=1}^d\mu_{0,i}$, phase $\ell$ evolves only coordinates in $V_\ell$ under independent conditional heat-bath generators
\begin{equation}
L_\ell(x,x^{i\to a})=p_i(a\mid x_{\Pa(i)}),
\qquad i\in V_\ell,\; a\ne x_i.
\label{eq:app-layer-rate}
\end{equation}

\begin{lemma}[One-coordinate heat bath]
\label{lem:heatbath}
Let $\pi$ be a distribution on $[S]$ and let $L(b,a)=\pi(a)$ for $a\ne b$, with diagonal entries making rows sum to zero. From any initial distribution $\mu_{0,i}$ on $[S]$,
\begin{equation}
\mu_t=(1-e^{-t})\pi+e^{-t}\mu_{0,i}.
\label{eq:heatbath-solution}
\end{equation}
If $\min_{a\in[S]}\pi(a)\ge\alpha$, then
\begin{equation}
\KL(\mu_t\Vert\pi)\le e^{-2t}/\alpha.
\label{eq:heatbath-kl}
\end{equation}
\end{lemma}

\begin{proof}
For each symbol $a\in[S]$,
\[
\dot\mu_t(a)=\sum_{b\ne a}\mu_t(b)\pi(a)
-\mu_t(a)\sum_{c\ne a}\pi(c)
=\pi(a)-\mu_t(a),
\]
whose unique solution from $\mu_{0,i}$ is Eq.~\eqref{eq:heatbath-solution}. Writing $\eta=e^{-t}$, Eq.~\eqref{eq:basic-div} gives
\begin{align*}
\KL(\mu_t\Vert\pi)
&\le\chi^2(\mu_t\Vert\pi)
=\eta^2\chi^2(\mu_{0,i}\Vert\pi)\\
&=\eta^2\left(\sum_{a\in[S]}\frac{\mu_{0,i}(a)^2}{\pi(a)}-1\right)
\le\eta^2/\alpha,
\end{align*}
since $\sum_{a\in[S]}\mu_{0,i}(a)^2\le1$.
\end{proof}

\begin{lemma}[Layer invariant]
\label{lem:layer-invariant}
Immediately before layer $V_\ell$ runs, the coordinates in $V_\ell\cup\cdots\cup V_h$ retain their joint product law $\prod_{j\ge\ell}\prod_{i\in V_j}\mu_{0,i}$ independently of $\bigcup_{j<\ell}V_j$. Immediately after running phase $\ell$ for duration $T\ge0$, coordinates in $V_\ell$ are conditionally independent given earlier layers with conditionals
\begin{equation}
q_i^T(\cdot\mid x_{\Pa(i)})
=(1-e^{-T})p_i(\cdot\mid x_{\Pa(i)})+e^{-T}\mu_{0,i}.
\label{eq:layer-conditional}
\end{equation}
\end{lemma}

\begin{proof}
Product initialization establishes the base case $\ell=1$. During phase $\ell$, transition rates depend exclusively on $\bigcup_{j<\ell}V_j$, which remain frozen throughout phase $\ell$. Conditional on those frozen parents, coordinates $i\in V_\ell$ start independently from $\mu_{0,i}$ and evolve with independent Poisson clocks and jump draws, so Lemma~\ref{lem:heatbath} yields the conditional product in Eq.~\eqref{eq:layer-conditional}. Coordinates in $\bigcup_{j>\ell}V_j$ neither move nor influence earlier rates, completing the induction across $\ell=1,\ldots,h$.
\end{proof}

\begin{theorem}[Layered denoising upper bound]
\label{thm:layered-app}
Running each of the $h$ layer phases for duration $T\ge0$ produces a distribution $q$ satisfying
\begin{equation}
\KL(q\Vert p)\le d e^{-2T}/\alpha.
\label{eq:layered-kl-app}
\end{equation}
Consequently, $T\ge\tfrac12\pos{\log(d/(\alpha\varepsilon))}$ achieves $\KL(q\Vert p)\le\varepsilon$ and $\cC_{\rm round}(p,\sqrt{\varepsilon/2})\le h\lceil T\rceil$ in $h\lceil T\rceil$ bounded-rate rounds. If $G$ has maximum indegree $k$, tabulating the conditional rates uses at most $O(dS^{k+1})$ entries.
\end{theorem}

\begin{proof}
By Lemma~\ref{lem:layer-invariant}, the terminal law $q$ factors over the same DAG $G$ as $p$ with node conditionals $q_i^T(\cdot\mid x_{\Pa(i)})$ given by Eq.~\eqref{eq:layer-conditional}. Applying Eq.~\eqref{eq:heatbath-kl} pointwise to every parent configuration and summing via the DAG chain rule in Eq.~\eqref{eq:kl-dag-chain} gives
\begin{align*}
\KL(q\Vert p)
&=\sum_{i=1}^d\mathbb E_{X_{\Pa(i)}\sim q}\KL\big(q_i^T(\cdot\mid X_{\Pa(i)})\\
&\hspace{7.5em}\Vert p_i(\cdot\mid X_{\Pa(i)})\big)
\le de^{-2T}/\alpha.
\end{align*}
Partitioning each duration-$T$ phase into $\lceil T\rceil$ unit-bounded intervals (each having per-coordinate outgoing refresh rate $\sum_{a\ne x_i}p_i(a\mid x_{\Pa(i)})=1-p_i(x_i\mid x_{\Pa(i)})\le1$) yields $h\lceil T\rceil$ bounded-rate rounds, and Pinsker's inequality converts $\KL(q\Vert p)\le\varepsilon$ into $\TV(q,p)\le\sqrt{\varepsilon/2}$. Finally, each vertex $i$ has at most $S^k$ parent contexts and stores an $S$-vector per context, totaling $O(dS^{k+1})$ rate entries.
\end{proof}

\subsection{Closed-form phase implementation}

Conditional on already finalized parent layers, each active coordinate $i\in V_\ell$ has the exact finite-time transition kernel
\begin{equation}
\begin{aligned}
K_{i,T}(b,a)&=e^{-T}\mathbf 1\{a=b\}\\
&\quad+(1-e^{-T})p_i(a\mid x_{\Pa(i)}).
\end{aligned}
\label{eq:closed-kernel}
\end{equation}
Simulating one bounded-rate round of duration $\tau\in(0,1]$ therefore requires no approximate ODE or $\tau$-leaping discretization: each active coordinate $i\in V_\ell$ independently draws a Bernoulli refresh indicator of probability $1-e^{-\tau}$ and, upon refresh, samples a replacement symbol from $p_i(\cdot\mid x_{\Pa(i)})$. Splitting a phase of horizon $T$ across $\lceil T\rceil$ bounded-rate rounds composes kernels of the identical form because retention probabilities $e^{-\tau_1}e^{-\tau_2}=e^{-(\tau_1+\tau_2)}$ multiply, requiring just one parallel evaluation of the active conditionals per bounded-rate round.

While multiple coordinates within $V_\ell$ jump during the same bounded-rate round, their Poisson clocks and symbol draws are conditionally independent given $\bigcup_{j<\ell}V_j$. Cross-coordinate and cross-cut dependence enters exclusively through the parent configurations read by $p_i(\cdot\mid x_{\Pa(i)})$, which is precisely the information flow charged in our lower bounds below.

\subsection{Robustness to learned conditionals}

Suppose normalized learned conditionals $\widehat p_i(\cdot\mid z)$ satisfy the uniform log-ratio bound
\begin{equation}
\left|\log\frac{\widehat p_i(a\mid z)}{p_i(a\mid z)}\right|\le\rho
\quad\text{for all }(i,z,a).
\label{eq:ratio-app}
\end{equation}

\begin{theorem}[Learned-rate robustness]
\label{thm:robust-app}
Under the setting of Theorem~\ref{thm:layered-app}, starting from any product distribution $\mu_0=\prod_{i=1}^d\mu_{0,i}$ and running each layer for duration $T\ge0$ with $\widehat p_i$ in place of $p_i$ in Eq.~\eqref{eq:app-layer-rate} yields
\begin{equation}
\KL(q\Vert p)\le d\rho+d e^{-T}\log(1/\alpha).
\label{eq:robust-app}
\end{equation}
Consequently, $\rho\le\varepsilon/(2d)$ and $T\ge\pos{\log(2d\log(1/\alpha)/\varepsilon)}$ achieve $\KL(q\Vert p)\le\varepsilon$ in $h\lceil T\rceil$ bounded-rate rounds.
\end{theorem}

\begin{proof}
Lemma~\ref{lem:layer-invariant} applies verbatim with $\widehat p_i$ replacing $p_i$, so $q$ still factors over $G$ with conditionals $q_i^T=(1-\eta)\widehat p_i+\eta\mu_{0,i}$ for $\eta=e^{-T}$. Convexity of KL divergence in its first argument gives
\[
\KL(q_i^T\Vert p_i)
\le(1-\eta)\KL(\widehat p_i\Vert p_i)
+\eta\KL(\mu_{0,i}\Vert p_i).
\]
By Eq.~\eqref{eq:ratio-app}, $\KL(\widehat p_i\Vert p_i)=\sum_a \widehat p_i(a\mid z)\log(\widehat p_i(a\mid z)/p_i(a\mid z))\le\rho$. Since $\sum_a\mu_{0,i}(a)\log\mu_{0,i}(a)\le0$ and $p_i(a\mid z)\ge\alpha$, we also have
\[
\KL(\mu_{0,i}\Vert p_i)
=\sum_{a\in[S]} \mu_{0,i}(a)\log\frac{\mu_{0,i}(a)}{p_i(a\mid z)}
\le\log(1/\alpha).
\]
Summing the $d$ conditional bounds via Eq.~\eqref{eq:kl-dag-chain} establishes Eq.~\eqref{eq:robust-app}.
\end{proof}

In Eq.~\eqref{eq:robust-app}, $d\rho$ captures persistent rate-estimation error that remains as $T\to\infty$, whereas $d e^{-T}\log(1/\alpha)$ captures finite-horizon relaxation (with Theorem~\ref{thm:layered-app} recovering the sharper $d e^{-2T}/\alpha$ rate when $\rho=0$). If unnormalized network logits $g_i(a,z)$ satisfy $|g_i(a,z)-\log p_i(a\mid z)-c_i(z)|\le\xi$ up to a context-dependent offset $c_i(z)$, then each pointwise likelihood ratio $r_i(a\mid z)=e^{g_i(a,z)-c_i(z)}/p_i(a\mid z)$ lies in $[e^{-\xi},e^\xi]$, and so does the probability-weighted normalizer
\[
\sum_{b\in[S]} e^{g_i(b,z)-c_i(z)}
=\sum_{b\in[S]} p_i(b\mid z)\,r_i(b\mid z)\in[e^{-\xi},e^\xi].
\]
Dividing $e^{g_i(a,z)-c_i(z)}$ by this normalizer gives $e^{-2\xi}\le\widehat p_i(a\mid z)/p_i(a\mid z)\le e^{2\xi}$, verifying Eq.~\eqref{eq:ratio-app} with $\rho=2\xi$.

\begin{proposition}[Parallel product denoising]
\label{prop:product-app}
For a product target $p(x)=\prod_{i=1}^d p_i(x_i)$ with $\min_{i,a}p_i(a)\ge\alpha>0$, a single parallel phase of duration $T\ge0$ achieves $\KL(q_T\Vert p)\le d e^{-2T}/\alpha$, so $O(1+\pos{\log(d/(\alpha\varepsilon))})$ bounded-rate rounds suffice.
\end{proposition}
\begin{proof}
Apply Theorem~\ref{thm:layered-app} with $h=1$ and $k=0$.
\end{proof}

\begin{corollary}[Finite-state universality]
\label{cor:universal-app}
Every full-support law $p$ on $[S]^d$ admits a chain-rule DAG of depth at most $d$, yielding $O(d[1+\pos{\log(d/(\alpha\varepsilon))}])$ bounded-rate rounds via Theorem~\ref{thm:layered-app}. For an arbitrary target $p$, mixing with the uniform distribution $\nu$ on $[S]^d$ via $p^\delta=(1-\delta)p+\delta\nu$ ($0<\delta\le1$) gives $\TV(p^\delta,p)\le\delta$ and chain-rule conditional masses at least $\delta S^{-d}$, with chain-rule tables of size $O(dS^d)$.
\end{corollary}

\begin{proof}
Setting $\Pa(i)=\{1,\ldots,i-1\}$ gives depth $h\le d$ and table size $\sum_{i=1}^d S^i=O(dS^d)$. For $p^\delta$, $\TV(p^\delta,p)=\delta\TV(\nu,p)\le\delta$, and for every prefix $z\in[S]^{i-1}$ and symbol $a\in[S]$,
\[
p^\delta(X_{<i}=z,X_i=a)\ge S^{d-i}\delta S^{-d}=\delta S^{-i},
\]
so $p^\delta(X_i=a\mid X_{<i}=z)\ge\delta S^{-i}\ge\delta S^{-d}$ since $p^\delta(X_{<i}=z)\le1$. Applying Theorem~\ref{thm:layered-app} to $p^\delta$ and using $\TV(q,p)\le\TV(q,p^\delta)+\delta$ completes the proof.
\end{proof}

\section{Cut-Capacity Calculus}

Across a nontrivial partition $[d]=A\sqcup\bar A$ ($\bar A=[d]\setminus A$), recall that the cut capacity of a Markov kernel $K$ on $[S]^A\times[S]^{\bar A}$ is
\[
\capc_{A:\bar A}(K)=\sup_\mu
\pos{I_{\mu K}(X_A;X_{\bar A})-I_\mu(X_A;X_{\bar A})}.
\]

\begin{proposition}[Capacity calculus]
\label{prop:calculus-app}
For Markov kernels on $[S]^A\times[S]^{\bar A}$:
\begin{enumerate}
\item $\capc_{A:\bar A}(K_1K_2)\le\capc_{A:\bar A}(K_1)+\capc_{A:\bar A}(K_2)$.
\item If $K=K_A\otimes K_{\bar A}$ acts locally with independent randomness, then $\capc_{A:\bar A}(K)=0$.
\item Revealing an input-independent random index $J$ across the cut followed by $K_J$ has capacity at most $H(J)+\sup_j\capc_{A:\bar A}(K_j)$. For an input-dependent shared transcript $\Pi$ with $h_\Pi=\sup_\mu H_\mu(\Pi)$ followed by $K_\Pi$,
\[
\capc_{A:\bar A}(K)\le 2h_\Pi+\sup_\pi\capc_{A:\bar A}(K_\pi),
\]
sharpening to $h_\Pi+\sup_\pi\capc_{A:\bar A}(K_\pi)$ when $\Pi$ is one-way.
\end{enumerate}
\end{proposition}

\begin{proof}
Writing $\mu_1=\mu K_1$, we telescope
\begin{align*}
I_{\mu K_1K_2}(X_A;X_{\bar A})&-I_\mu(X_A;X_{\bar A})\\
&=[I_{\mu_1 K_2}(X_A;X_{\bar A})-I_{\mu_1}(X_A;X_{\bar A})]\\
&\quad+[I_{\mu K_1}(X_A;X_{\bar A})-I_\mu(X_A;X_{\bar A})]\\
&\le\capc_{A:\bar A}(K_2)+\capc_{A:\bar A}(K_1),
\end{align*}
and take the positive part and supremum over $\mu$. Product channels satisfy $I_{\mu(K_A\otimes K_{\bar A})}(X_A;X_{\bar A})\le I_\mu(X_A;X_{\bar A})$ by two applications of data processing.

For a shared transcript $\Pi$ and $c=\sup_\pi\capc_{A:\bar A}(K_\pi)$, adjoining $\Pi$ to both outputs gives
\begin{align*}
I(X_A';X_{\bar A}')
&\le I(X_A',\Pi;X_{\bar A}',\Pi)\\
&=H_\mu(\Pi)+I(X_A';X_{\bar A}'\mid\Pi)\\
&\le H_\mu(\Pi)+I(X_A;X_{\bar A}\mid\Pi)+c.
\end{align*}
By the mutual-information chain rule,
\begin{align*}
&I(X_A;X_{\bar A}\mid\Pi)-I(X_A;X_{\bar A})\\
&\quad=I(\Pi;X_{\bar A}\mid X_A)-I(\Pi;X_{\bar A})\le H_\mu(\Pi).
\end{align*}
When $\Pi$ is sent one-way from $A$ to $\bar A$, the Markov chain $\Pi-X_A-X_{\bar A}$ forces $I(\Pi;X_{\bar A}\mid X_A)=0$ (and symmetrically from $\bar A$ to $A$). When $J$ is independent of $(X_A,X_{\bar A})$, $I(X_A;X_{\bar A}\mid J)=I(X_A;X_{\bar A})$, leaving $H(J)+c$.
\end{proof}

\begin{proposition}[Coordinate locality alone is insufficient]
\label{prop:no-local-app}
There exists a single synchronous round modifying tokens solely via per-coordinate substitutions that maps independent noise to the exact $m$-bit copy target and has cut capacity $m\log2$.
\end{proposition}

\begin{proof}
Choose two designated bit symbols in $[S]$, fix a coordinatewise projection $f:[S]\to\bits$ leaving both designated symbols invariant, and define the deterministic kernel $K((x_A,x_{\bar A}),(f(x_A),f(x_A)))=1$ on equal-length blocks $|A|=|\bar A|=m$, where $f$ acts coordinatewise. Conditional on $x_A$, the update factors into individual coordinate overwrites across $[d]$, and for any input law $\mu$,
\[
I_{\mu K}(X_A;X_{\bar A})-I_\mu(X_A;X_{\bar A})
\le H_{\mu K}(X_A)\le m\log2.
\]
Initializing $X_A$ and $X_{\bar A}$ independently and uniformly over the two designated bit symbols achieves $I_\mu=0$, $I_{\mu K}=m\log2$, and outputs the exact copy target.
\end{proof}

\section{Continuity and the Copy Lower Bound}

For distributions $P,Q$ on an alphabet of size $M\ge2$ satisfying $\TV(P,Q)\le\delta<1/2$, Fannes--Audenaert continuity gives
\begin{equation}
\begin{aligned}
|H(P)-H(Q)|&\le\delta\log(M-1)+h_2(\delta)\\
&\le\delta\log M+h_2(\delta).
\end{aligned}
\label{eq:entropy-cont}
\end{equation}

\begin{lemma}[Mutual-information continuity]
\label{lem:mi-cont}
Let $P,Q$ be distributions on $[S]^A\times[S]^{\bar A}$ with $|A|+|\bar A|=d$ and $\TV(P,Q)\le\delta<1/2$. Then
\begin{equation}
|I_P(X_A;X_{\bar A})-I_Q(X_A;X_{\bar A})|
\le2\delta d\log S+3h_2(\delta).
\label{eq:mi-general}
\end{equation}
If $|A|=|\bar A|=m$ and $P=P_{\rm copy}$ replicates a uniform $m$-bit string on two designated symbols, then for any ambient alphabet size $S\ge2$,
\begin{equation}
I_Q(X_A;X_{\bar A})\ge
m\log2-4\delta m\log2-3h_2(\delta).
\label{eq:copy-cont}
\end{equation}
\end{lemma}

\begin{proof}
Marginalization contracts TV distance, so applying Eq.~\eqref{eq:entropy-cont} to the marginals on $[S]^A$, $[S]^{\bar A}$ and the joint law on $[S]^d$ gives Eq.~\eqref{eq:mi-general}. For $P_{\rm copy}$, apply the coordinatewise projection onto the two designated bit symbols independently on $A$ and $\bar A$. This local map leaves $P_{\rm copy}$ invariant, sends $Q$ to $\bar Q$ with $\TV(\bar Q,P_{\rm copy})\le\delta$, and satisfies $I_Q(X_A;X_{\bar A})\ge I_{\bar Q}(X_A;X_{\bar A})$ by data processing. Since $\bar Q$ has marginal alphabets of size $2^m$ and joint alphabet of size $2^{2m}$, and all three entropies under $P_{\rm copy}$ equal $m\log2$, applying Eq.~\eqref{eq:entropy-cont} yields Eq.~\eqref{eq:copy-cont}.
\end{proof}

\begin{theorem}[Capacity-limited round lower bound]
\label{thm:capacity-app}
Let $q_0$ be independent across $(A,\bar A)$ and $q_N=q_0K_1\cdots K_N$ with $\capc_{A:\bar A}(K_t)\le B$ ($B>0$). If $p$ is either the $m$-bit copy law $P_{\rm copy}$ or the uniform law on the two-type balanced-bracket family $\{\ell_{z_1}\cdots\ell_{z_m}r_{z_m}\cdots r_{z_1}:z\in\bits^m\}$, and $\TV(q_N,p)\le\delta<1/2$, then
\[
N\ge
\frac{m\log2-4\delta m\log2-3h_2(\delta)}{B}.
\]
\end{theorem}

\begin{proof}
For $P_{\rm copy}$, $I_{q_0}(X_A;X_{\bar A})=0$ and Proposition~\ref{prop:calculus-app} give $I_{q_N}(X_A;X_{\bar A})\le NB$, which combined with Eq.~\eqref{eq:copy-cont} yields the bound. For the balanced-bracket witness, locally map $\ell_0,\ell_1$ to $0,1$ on $A$ (sending any other symbol to $0$) and map $r_0,r_1$ to $0,1$ on $\bar A$ while reversing coordinate order on $\bar A$. Because these local maps transform the uniform bracket target into $P_{\rm copy}$, contract TV distance, and cannot increase cross-cut mutual information, the identical lower bound holds.
\end{proof}

When $q_0$ has initial cross-cut mutual information $I_0$, telescoping gives $I_0+NB\ge I_{q_N}(X_A;X_{\bar A})$, subtracting $I_0$ from the numerator; likewise, $\KL(q_N\Vert p)\le2\delta^2$ implies $\TV(q_N,p)\le\delta$ by Pinsker's inequality, and for odd $d$ embedding $m=\lfloor d/2\rfloor$ copied bits preserves the $\Omega(d/B)$ scaling for fixed $\delta<1/4$.

\section{Message and Locality Instantiations}

\begin{theorem}[Message and locality instantiations]
\label{thm:instantiation-app}
Fix a partition $(A,\bar A)$ of $[d]$.
\begin{enumerate}
\item A one-way message $M$ taking at most $2^b$ values from $A$ to $\bar A$ followed by independent local updates satisfies $\capc_{A:\bar A}(K)\le b\log2$.
\item If pre-round cross-cut reads are restricted to boundary subsets $U\subseteq A$ and $W\subseteq\bar A$ of at most $w$ coordinates each and subsequent local updates use conditionally independent private randomness, then
\[
\capc_{A:\bar A}(K)\le\sup_\mu\{H_\mu(X_U)+H_\mu(X_W)\}\le2w\log S.
\]
Augmenting the round with an input-dependent shared $b$-bit transcript adds at most $2b\log2$ (or $b\log2$ for a one-way transcript or input-independent public index).
\end{enumerate}
\end{theorem}

\begin{proof}
Item~1 is proved in Lemma~\ref{lem:message-app}, and the boundary-read bound in Lemma~\ref{lem:window-app}. Applying Proposition~\ref{prop:calculus-app} to the post-read enlarged local states $(X_A,X_W)$ and $(X_{\bar A},X_U)$ yields the additional transcript terms.
\end{proof}

\begin{lemma}[One-way message capacity]
\label{lem:message-app}
If $P(x_A',x_{\bar A}',m\mid x_A,x_{\bar A})=P(m\mid x_A)P_A(x_A'\mid x_A,m)P_{\bar A}(x_{\bar A}'\mid x_{\bar A},m)$ with $|\mathcal M|\le2^b$, then $\capc_{A:\bar A}(K)\le b\log2$.
\end{lemma}

\begin{proof}
By data processing and the Markov relation $M-X_A-X_{\bar A}$,
\begin{align*}
I(X_A';X_{\bar A}')
&\le I(X_A,M;X_{\bar A},M)\\
&=I(X_A,M;X_{\bar A})+H(M\mid X_{\bar A})\\
&=I(X_A;X_{\bar A})+H(M\mid X_{\bar A})\\
&\le I(X_A;X_{\bar A})+b\log2
\end{align*}
for every input law $\mu$.
\end{proof}

\paragraph{Interactive transcripts and window reads.}
For a general interactive transcript $\Pi$ depending on both $X_A$ and $X_{\bar A}$, adjoining $\Pi$ sequentially to each argument gives
\begin{equation}
I(X_A,\Pi;X_{\bar A},\Pi)
\le I(X_A;X_{\bar A})+2H(\Pi),
\label{eq:interactive-bound}
\end{equation}
so a $b$-bit interactive transcript adds at most $2b\log2$ nats without directional restrictions, whereas an input-independent public index $J$ observed by both sides adds at most $H(J)$ (or zero when both target and sampler laws are conditioned on fixed $J$).

\begin{lemma}[Window-local capacity]
\label{lem:window-app}
Let $U\subseteq A$ and $W\subseteq\bar A$ each contain at most $w$ pre-round coordinates over $[S]$. If $X_A'$ depends only on $(X_A,X_W)$ and $X_{\bar A}'$ only on $(X_{\bar A},X_U)$ with conditionally independent private randomness, then
\[
\capc_{A:\bar A}(K)\le\sup_\mu\{H_\mu(X_U)+H_\mu(X_W)\}\le2w\log S.
\]
\end{lemma}

\begin{proof}
For any input law $\mu$, data processing bounds $I(X_A';X_{\bar A}')$ by $I(X_A,X_W;X_{\bar A},X_U)$, and two applications of the chain rule yield
\begin{align*}
I(X_A,X_W;X_{\bar A})
&=I(X_A;X_{\bar A})+I(X_W;X_{\bar A}\mid X_A)\\
&\le I(X_A;X_{\bar A})+H_\mu(X_W),\\
I(X_A,X_W;X_{\bar A},X_U)
&=I(X_A,X_W;X_{\bar A})\\
&\quad+I(X_A,X_W;X_U\mid X_{\bar A})\\
&\le I(X_A,X_W;X_{\bar A})+H_\mu(X_U),
\end{align*}
with $H_\mu(X_U),H_\mu(X_W)\le w\log S$.
\end{proof}

\begin{corollary}[Synchronous local denoising lower bound]
\label{cor:local-app}
On a $2m$-node path partitioned at the midpoint into $A=\{1,\ldots,m\}$ and $\bar A=\{m+1,\ldots,2m\}$ with cut-independent initialization, any one-pass synchronous denoiser of radius $w\ge1$ using independent private randomness that achieves TV error $\delta<1/2$ on copy or typed Dyck satisfies
\[
N\ge
\frac{m\log2-4\delta m\log2-3h_2(\delta)}{2w\log S},
\]
giving $N=\Omega(d/(w\log S))$ at fixed $\delta<1/4$ ($d=2m$). Including an input-dependent $b$-bit shared transcript per round replaces $2w\log S$ by $2w\log S+2b\log2$ (or $2w\log S+b\log2$ for a one-way transcript or public index).
\end{corollary}

\begin{proof}
A synchronous radius-$w$ update across the midpoint reads at most $w$ pre-round tokens on each side, so Theorem~\ref{thm:instantiation-app} and Theorem~\ref{thm:capacity-app} yield the stated bounds.
\end{proof}

Notice that Lemma~\ref{lem:window-app} and Corollary~\ref{cor:local-app} bound a synchronous kernel that reads pre-round states within radius $w$ once per round, whereas a continuous-time local generator can chain multiple jumps within a unit interval and requires its own semigroup propagation estimate.

\section{General Space--Time Cut Profiles}

Let $\mathcal H=(V,E)$ be a connected communication graph. Each vertex $v\in V$ holds a persistent state $Y_v^t\in\mathcal Y_v$ (containing its finite output register $X_v\in\mathcal X_v$, message buffers, and caches), initialized independently across vertices as $(Y_v^0)_{v\in V}$. A synchronous radius-one protocol updates
\begin{equation}
Y_v^{t+1}=F_{v,t}\big((Y_w^t)_{w\in N[v]},\,\Xi_v^t\big),
\label{eq:local-update}
\end{equation}
with mutually independent private coins $\Xi_v^t$ independent of $(Y_v^0)_{v\in V}$. Across a vertex partition $C=(A,\bar A)$, suppose every round's full-state kernel satisfies $\capc_{A:\bar A}(K_t)\le B_C$ on $\mathcal Y_A\times\mathcal Y_{\bar A}$. For $u\in A$ and $v\in\bar A$, recall the clearance
\begin{equation}
r_C(u,v)=\min\{\operatorname{dist}_{\mathcal H}(u,\bar A)-1,
\operatorname{dist}_{\mathcal H}(v,A)-1\},
\label{eq:clearance-app}
\end{equation}
and for $M_u=|\mathcal X_u|,M_v=|\mathcal X_v|\ge2$,
\begin{align}
\Delta_\delta(M_u,M_v)
&=\delta\log(M_u-1)+\delta\log(M_v-1)\nonumber\\
&\quad+\delta\log(M_uM_v-1)+3h_2(\delta).
\label{eq:delta-app}
\end{align}

\begin{lemma}[Endpoint mutual-information continuity]
\label{lem:endpoint-cont}
If $\TV(q_{uv},p_{uv})\le\delta<1/2$, then
\[
I_q(X_u;X_v)\ge I_p(X_u;X_v)-\Delta_\delta(M_u,M_v).
\]
\end{lemma}

\begin{proof}
Marginalization contracts TV distance; applying Eq.~\eqref{eq:entropy-cont} to the $M_u$-state and $M_v$-state marginals and the $M_uM_v$-state joint law via $I(X_u;X_v)=H(X_u)+H(X_v)-H(X_u,X_v)$ yields the bound.
\end{proof}

\begin{lemma}[Light-cone independence]
\label{lem:light-cone}
Under Eq.~\eqref{eq:local-update}, every $Y_w^t$ is a deterministic function of initial states and private coins at vertices within distance $t$ of $w$; hence $\operatorname{dist}_{\mathcal H}(u,v)>2N$ implies that $Y_u^N$ and $Y_v^N$ are independent.
\end{lemma}

\begin{proof}
Induction on $t$ is immediate from Eq.~\eqref{eq:local-update}: at $t=0$, $Y_w^0$ depends only on $w$, and step $t+1$ reads neighbors $N[w]$ whose radius-$t$ source balls lie within distance $t+1$ of $w$, together with $\Xi_w^t$ at $w$. When $\operatorname{dist}_{\mathcal H}(u,v)>2N$, the radius-$N$ balls around $u$ and $v$ are disjoint, so independence of initial states and private coins makes $Y_u^N$ and $Y_v^N$ independent.
\end{proof}

\begin{theorem}[Space--time cut profile]
\label{thm:profile-app}
Let $q_N$ be the output of Eq.~\eqref{eq:local-update} satisfying $\TV(q_N,p)\le\delta<1/2$. For any partition $C=(A,\bar A)$ and $u\in A,v\in\bar A$, put $J_{p,\delta}(u,v)=I_p(X_u;X_v)-\Delta_\delta(M_u,M_v)$. Whenever $J_{p,\delta}(u,v)>0$ and $B_C>0$,
\begin{equation}
N\ge
\left\lceil r_C(u,v)+\frac{J_{p,\delta}(u,v)}{B_C}\right\rceil,
\label{eq:profile-app}
\end{equation}
and maximizing Eq.~\eqref{eq:profile-app} over all such $(C,u,v)$ satisfying $J_{p,\delta}(u,v)>0$ and $B_C>0$ remains valid.
\end{theorem}

\begin{proof}
By Lemma~\ref{lem:endpoint-cont}, $I_{q_N}(X_u^N;X_v^N)\ge J_{p,\delta}(u,v)>0$. If $N\le r_C(u,v)$, the radius-$N$ source balls around $u$ and $v$ lie inside the disjoint sets $A$ and $\bar A$, forcing $I_{q_N}(X_u^N;X_v^N)=0$, a contradiction. Thus $T=N-r_C(u,v)\ge1$. Over the final $r_C(u,v)$ rounds, the backward cones of $u$ and $v$ remain confined to $A$ and $\bar A$, so $X_u^N$ and $X_v^N$ are local randomized functions of $Y_A^T$ and $Y_{\bar A}^T$ driven by disjoint private coins. Data processing and $T$-step capacity composition from $I(Y_A^0;Y_{\bar A}^0)=0$ give
\begin{align*}
J_{p,\delta}(u,v)
&\le I_{q_N}(X_u^N;X_v^N)\le I(Y_A^T;Y_{\bar A}^T)\\
&\le T B_C=(N-r_C(u,v))B_C,
\end{align*}
and integrality of $N$ yields Eq.~\eqref{eq:profile-app}.
\end{proof}

\begin{suppcor}[Block-endpoint space--time profile]
\label{cor:block-profile-app}
For nonempty vertex subsets $U\subseteq A$ and $W\subseteq\bar A$ with product alphabet sizes $M_U=\prod_{u\in U}|\mathcal X_u|\ge2$ and $M_W=\prod_{w\in W}|\mathcal X_w|\ge2$, define
\[
r_C(U,W)=\min\{\operatorname{dist}_{\mathcal H}(U,\bar A),
\operatorname{dist}_{\mathcal H}(W,A)\}-1
\]
and $J_{p,\delta}(U,W)=I_p(X_U;X_W)-\Delta_\delta(M_U,M_W)$. Under Eq.~\eqref{eq:local-update}, whenever $\TV(q_N,p)\le\delta<1/2$, $J_{p,\delta}(U,W)>0$, and $B_C>0$,
\[
N\ge\left\lceil r_C(U,W)+\frac{J_{p,\delta}(U,W)}{B_C}\right\rceil.
\]
In particular, if $X_U=X_W=Z$ exactly replicates a shared string $Z$ ($\delta=0$), then $J_{p,0}(U,W)=H(Z)$, which equals $m\log2$ when $Z\sim\operatorname{Unif}(\bits^m)$.
\end{suppcor}

\begin{proof}
Applying Lemma~\ref{lem:endpoint-cont} to the composite block variables $(X_U,X_W)$ gives $I_{q_N}(X_U^N;X_W^N)\ge J_{p,\delta}(U,W)>0$. Because the radius-$r$ backward source cone of a vertex set is the union of its vertices' radius-$r$ balls, $N\le r_C(U,W)$ would keep the backward cones of $U$ and $W$ strictly inside $A$ and $\bar A$, forcing $I_{q_N}(X_U^N;X_W^N)=0$. Truncating at $T=N-r_C(U,W)\ge1$ keeps the remaining $r_C(U,W)$-step cones of $U$ and $W$ inside $A$ and $\bar A$, so $J_{p,\delta}(U,W)\le I(Y_A^T;Y_{\bar A}^T)\le(N-r_C(U,W))B_C$.
\end{proof}

\begin{suppcor}[Correlated initialization]
\label{cor:profile-prior-app}
Under Eq.~\eqref{eq:local-update} with $I(Y_A^0;Y_{\bar A}^0)\le I_0(C)$ in place of independent initialization, if $\TV(q_N,p)\le\delta<1/2$, $B_C>0$, and $J_{p,\delta}(u,v)>I_0(C)$, then
\[
N\ge\left\lceil r_C(u,v)+
\frac{J_{p,\delta}(u,v)-I_0(C)}{B_C}\right\rceil.
\]
\end{suppcor}

\begin{proof}
If $N\le r_C(u,v)$, separate local processing gives $I_{q_N}(X_u^N;X_v^N)\le I_0(C)<J_{p,\delta}(u,v)$, impossible. For $T=N-r_C(u,v)\ge1$, telescoping gives $I(Y_A^T;Y_{\bar A}^T)\le I_0(C)+TB_C$, and rearranging completes the proof.
\end{proof}

\begin{suppcor}[Finite-precision sparse communication]
\label{cor:sparse-app}
If each round's cross-cut transcript can be encoded in $q_Cb$ bits and the remaining full-state updates factor across $(A,\bar A)$ given the transcript, then $\capc_{A:\bar A}(K_t)\le2q_Cb\log2$ (admitting $B_C=2q_Cb\log2$), and under the assumptions of Theorem~\ref{thm:profile-app} with $q_Cb>0$ and $J_{p,\delta}(u,v)>0$,
\[
N\ge\left\lceil r_C(u,v)+
\frac{J_{p,\delta}(u,v)}{2q_Cb\log2}\right\rceil,
\]
with the factor $2$ omitted when the transcript is one-way.
\end{suppcor}

\begin{proof}
Because $H_\mu(\Pi)\le q_Cb\log2$ for every $\mu$ and conditional local updates add zero capacity, Proposition~\ref{prop:calculus-app} and Theorem~\ref{thm:profile-app} give the result.
\end{proof}

\section{Architecture-Aligned Depth and Tight Tree Laws}

Let $\mathcal T=(V,E)$ be a tree with $|V|\ge2$ and radius $R=\operatorname{rad}(\mathcal T)$. Each vertex holds an $m$-bit output register initialized independently and uniformly, with independent local buffers and private coins; deleting an edge $e\in E$ induces a partition $(A_e,\bar A_e)$ subject to $\capc_{A_e:\bar A_e}(K_t)\le B$. Recall the tree-replication target
\begin{equation}
P_{\mathcal T,m}:\;
Z\sim\operatorname{Unif}(\bits^m),\; X_v=Z\;(v\in V).
\label{eq:tree-target-app}
\end{equation}

\begin{suppprop}[Aligned depth]
\label{prop:aligned-depth}
If $R=\operatorname{rad}(\mathcal T)$, the minimum depth of a DAG factorization of $P_{\mathcal T,m}$ using oriented edges of $\mathcal T$ is $\operatorname{dep}_{\mathcal T}(P_{\mathcal T,m})=R+1$.
\end{suppprop}

\begin{proof}
Rooting $\mathcal T$ at a center $c$ of eccentricity $R$, setting $X_c\sim\operatorname{Unif}(\bits^m)$, and enforcing $X_v=X_{\Pa(v)}$ along outward-oriented edges gives depth $R+1$. Conversely, in any $\mathcal T$-aligned DAG factorization, root vertices have no parents and are therefore mutually independent; because every pair of distinct vertices under $P_{\mathcal T,m}$ shares $m\log2>0$ nats, the DAG has a unique root $r$ from which every vertex is reachable along a directed tree path. The farthest vertex from $r$ lies at distance $\operatorname{ecc}(r)\ge R$, requiring at least $R+1$ topological layers.
\end{proof}

\begin{lemma}[Packet-pipelining invariant]
\label{lem:pipeline-app}
Root $\mathcal T$ at a center $c$ holding $n$ ordered packets $\Pi_1,\ldots,\Pi_n$ at $t=0$. If $c$ transmits $\Pi_j$ to all children in round $j$ ($1\le j\le n$) and every nonroot vertex forwards each newly received packet $\Pi_j$ to its children in the immediately following round, then a vertex at tree depth $\ell\ge1$ receives $\Pi_j$ at the end of round $\ell+j-1$. In particular, on a radius-$R$ tree every vertex holds all $n$ packets after $R+n-1$ rounds.
\end{lemma}

\begin{proof}
We induct on $\ell\ge1$. Depth-$1$ children of $c$ receive $\Pi_j$ at the end of round $j=1+j-1$. Assuming every depth-$\ell$ vertex receives $\Pi_j$ at the end of round $\ell+j-1$, it forwards $\Pi_j$ during round $\ell+j$, so each depth-$(\ell+1)$ child receives $\Pi_j$ at the end of round $(\ell+1)+j-1$. Maximizing $\ell+j-1$ over $1\le\ell\le R$ and $1\le j\le n$ yields $R+n-1$.
\end{proof}

Let $N^*_{\mathcal T,m}(\delta,B)$ be the minimum rounds needed to reach $\TV(q,P_{\mathcal T,m})\le\delta$, with $c_\delta(m)=(1-4\delta)m\log2-3h_2(\delta)$.

\begin{theorem}[Joint depth--bandwidth law]
\label{thm:joint-app}
For $R=\operatorname{rad}(\mathcal T)$, $B\ge\log2$, $b=\lfloor B/\log2\rfloor$, $\delta<1/4$, and $c_\delta(m)>0$,
\begin{equation}
\left\lceil R-1+\frac{c_\delta(m)}{B}\right\rceil
\le N^*_{\mathcal T,m}(\delta,B)
\le R+\left\lceil\frac mb\right\rceil-1,
\label{eq:joint-app}
\end{equation}
where the upper bound achieves $\delta=0$. Consequently, $N^*_{\mathcal T,m}(\delta,B)=\Theta(R+m/B)$ for fixed $\delta<1/4$ and large $m$.
\end{theorem}

\begin{proof}
Let $u,v$ be diameter endpoints of $\mathcal T$. Whether $\operatorname{diam}(\mathcal T)=2R-1$ (taking $e_\circ$ to be the central edge) or $\operatorname{diam}(\mathcal T)=2R$ (taking $e_\circ$ incident to the unique center along the path to $v$), the induced edge cut satisfies $r_{e_\circ}(u,v)=R-1$. With $M_u=M_v=2^m$, $\Delta_\delta(2^m,2^m)\le4\delta m\log2+3h_2(\delta)$ and $I_{P_{\mathcal T,m}}(X_u;X_v)=m\log2$, so Theorem~\ref{thm:profile-app} proves the lower bound.

For the upper bound, fix a center $c$, keep $Z=X_c^0$, split $Z$ into $n=\lceil m/b\rceil$ packets of at most $b$ bits (padding only the final packet if $b\nmid m$), and execute Lemma~\ref{lem:pipeline-app}, overwriting $X_v$ with $Z$ once all $n$ packets arrive at $v$. Across each edge $e$, at most one one-way $b$-bit packet crosses from the center's side to the child's side per round while all remaining updates are local, giving $\capc_{A_e:\bar A_e}(K_t)\le b\log2\le B$ by Lemma~\ref{lem:message-app}. Since $c_\delta(m)=\Theta(m)$ for fixed $\delta<1/4$ and $b=\Theta(B)$ for $B\ge\log2$, Eq.~\eqref{eq:joint-app} gives $\Theta(R+m/B)$.
\end{proof}

\subsection{Path-experiment protocol}

On the $(2R+1)$-vertex path $V=\{0,\ldots,2R\}$ centered at $c=R$, each vertex $v$ maintains an $m$-bit output register $X_v^t\in\bits^m$ and an $n$-slot packet buffer $B_v^t\in(\bits^b\cup\{\bot\})^n$ for $n=\lceil m/b\rceil$. At $t=0$, $(X_v^0)_{v\in V}$ are drawn i.i.d.\ from $\operatorname{Unif}(\bits^m)$, $B_c^0=(\Pi_1,\ldots,\Pi_n)$ holds the $b$-bit slices of $X_c^0$ (zero-padded in the final slice if $b\nmid m$), and $B_v^0=(\bot,\ldots,\bot)$ for $v\ne c$.
\begin{itemize}
\item \textbf{Pipelined broadcast.} In round $t\ge1$, for each vertex $v\ne c$ at distance $\ell=|v-c|$ with parent $p(v)=v+\operatorname{sign}(c-v)$ and scheduled slot $j=t-\ell+1$, whenever $1\le j\le n$ the parent sends across edge $\{p(v),v\}$ the $b$-bit wire word $M_{p(v)\to v}^t\in\bits^b$ equal to $B_{p(v)}^{t-1}[j]$ if $B_{p(v)}^{t-1}[j]\ne\bot$ and $0^b$ otherwise, and $v$ sets $B_v^t[j]=M_{p(v)\to v}^t$, leaving other slots unchanged. Because every cross-edge message lies in $\bits^b$ even on off-trajectory buffer states, the full-state kernel satisfies $\capc_{A_e:\bar A_e}(K_t)\le b\log2$ over all input laws $\mu$ by Lemma~\ref{lem:message-app}, while on initialized runs $B_{p(v)}^{t-1}[j]=\Pi_j\ne\bot$ at $t=\ell+j-1$. As soon as $B_v^t$ has no $\bot$ entries, vertex $v$ reconstructs $Z$ from $B_v^t$ and sets $X_v^t=Z$.
\item \textbf{Non-pipelined broadcast.} Packet $j\in\{1,\ldots,n\}$ is injected by $c$ only in round $(j-1)R+1$ and forwarded outward one hop per round via the same $b$-bit wire projection (mapping $\bot$ to $0^b$), reaching distance $\ell\in\{1,\ldots,R\}$ at round $(j-1)R+\ell$, with the same local output overwrite once all $n$ slots at $v$ are filled.
\end{itemize}

\begin{table}[t]
\centering
\small
\setlength{\tabcolsep}{4pt}
\begin{tabular}{@{}ccl@{}}
\toprule
$(R,m,b)$ & Protocol & Exact $\TV(q_t,P_{\mathcal T,m})$ ($t=0,\ldots,N$) \\
\midrule
$(2,2,1)$ & Pipelined & $\tfrac{255}{256},\;\tfrac{255}{256},\;\tfrac{15}{16},\;0$ \quad ($N=3$) \\[0.5mm]
$(2,2,1)$ & Non-pipel. & $\tfrac{255}{256},\;\tfrac{255}{256},\;\tfrac{255}{256},\;\tfrac{15}{16},\;0$ \quad ($N=4$) \\[1mm]
$(2,2,2)$ & Both & $\tfrac{255}{256},\;\tfrac{15}{16},\;0$ \quad ($N=2$) \\[1mm]
$(3,2,1)$ & Pipelined & $\tfrac{4095}{4096},\;\tfrac{4095}{4096},\;\tfrac{255}{256},\;\tfrac{15}{16},\;0$ \; ($N=4$) \\[0.5mm]
$(3,2,1)$ & Non-pipel. & $\tfrac{4095}{4096}\text{ ($t\le3$)},\;\tfrac{255}{256},\;\tfrac{15}{16},\;0$ \; ($N=6$) \\[1mm]
$(3,2,2)$ & Both & $\tfrac{4095}{4096},\;\tfrac{255}{256},\;\tfrac{15}{16},\;0$ \quad ($N=3$) \\
\bottomrule
\end{tabular}
\caption{Exact round-by-round TV distance $\TV(q_t,P_{\mathcal T,m})$ computed by enumerating all $2^{m(2R+1)}$ equiprobable initial states ($1{,}024$ states at $R=2$ and $16{,}384$ states at $R=3$). Whenever $k_t$ vertices have reconstructed $Z$ and the remaining $2R+1-k_t$ vertices retain independent uniform $m$-bit registers, $\TV(q_t,P_{\mathcal T,m})=1-2^{-m(2R+1-k_t)}$, dropping to $0$ precisely at $N=R+n-1$ (pipelined) and $N=Rn$ (non-pipelined), where $n=\lceil m/b\rceil$.}
\label{tab:exact-tv}
\end{table}

For the $100$-configuration sweep ($R\in\{1,2,4,8,16\}$, $m\in\{8,16,32,64,128\}$, $b\in\{1,2,4,8\}$), each configuration was evaluated in Python~3 on CPU across $32$ deterministic integer seeds $s\in\{0,\ldots,31\}$ (seeding \texttt{random.Random} with $((1000R+m)\cdot100+b)\cdot100+s$) to generate matched initial register draws $(X_v^0)_{v\in V}$ for both protocols, recording the round at which all buffers completed (zero variance across seeds) and verifying $X_v^N=X_c^0$ for all $v\in V$. On smaller instances ($R\in\{2,3\}$, $m=2$, $b\in\{1,2\}$), enumerating all $2^{m(2R+1)}$ initial states confirmed the exact trajectories in Table~\ref{tab:exact-tv}. Across the packet-count slices in Figure~1(a) ($n=\lceil m/b\rceil\in\{1,2,4,8,16,32,64,128\}$), pipelining scales additively from $4$ to $131$ rounds at $R=4$ (versus $4$ to $512$ without pipelining) and from $16$ to $143$ rounds at $R=16$ (versus $16$ to $2{,}048$ without pipelining), while Table~\ref{tab:radius-slice} reports the radius slice plotted in Figure~1(b) at $m=32,b=4$ ($n=8$), where $c_{0.05}(32)/(4\log2)\approx6.19$ yields $\lceil R-1+c_{0.05}(32)/B\rceil=R+6$.

\subsection{Broadcast-latent targets}

Consider $Z\in[K]$ ($K\ge2$) with prior $\pi$ and conditional product emissions
\begin{equation}
p_{\rm bl}(x_V)=\sum_{z=1}^K\pi(z)\prod_{v\in V}p_v(x_v\mid z)
\label{eq:broadcast-latent-app}
\end{equation}
on a radius-$R$ tree, where diameter endpoints $u,v$ admit local decoders $g_u,g_v$ satisfying $\Pr[g_u(X_u)\ne Z]\le\eta$ and $\Pr[g_v(X_v)\ne Z]\le\eta$ for $\eta<1/2$, and $f_K(\eta)=h_2(\eta)+\eta\log(K-1)$.

\begin{theorem}[Broadcast-latent law]
\label{thm:latent-app}
In the synchronous tree model with independent vertex initialization, if $G_{\delta,\eta}=H_\pi(Z)-2f_K(\eta)-\Delta_\delta(M_u,M_v)>0$ and $B>0$, any $B$-edge-limited sampler achieving $\TV(q_N,p_{\rm bl})\le\delta<1/2$ satisfies
\begin{equation}
N\ge\left\lceil R-1+\frac{G_{\delta,\eta}}B\right\rceil.
\label{eq:latent-lower-app}
\end{equation}
Conversely, with $b=\lfloor B/\log2\rfloor\ge1$ and $m_K=\lceil\log_2K\rceil$, an exact sampler requires at most
\begin{equation}
N\le R+\left\lceil\frac{m_K}b\right\rceil
\label{eq:latent-upper-app}
\end{equation}
rounds, giving $\Theta(R+H_\pi(Z)/B)$ optimal complexity under exact sampling when $H_\pi(Z)=\Theta(\log K)$ and $f_K(\eta)=o(H_\pi(Z))$.
\end{theorem}

\begin{proof}
By conditional independence $X_u-Z-X_v$ and the chain rule,
\begin{align*}
I_p(X_u;X_v)
&=I(Z;X_u)-I(Z;X_u\mid X_v)\\
&\ge H_\pi(Z)-H(Z\mid X_u)-H(Z\mid X_v).
\end{align*}
Writing $P_{e,u}=\Pr[g_u(X_u)\ne Z]\le\eta<1/2$, Fano's inequality yields
\begin{align*}
H(Z\mid X_u)&\le H(Z\mid g_u(X_u))\\
&\le h_2(P_{e,u})+P_{e,u}\log(K-1)\le f_K(\eta),
\end{align*}
and likewise $H(Z\mid X_v)\le f_K(\eta)$. Applying Theorem~\ref{thm:profile-app} across a central diameter edge ($r_{e_\circ}(u,v)=R-1$) gives Eq.~\eqref{eq:latent-lower-app}.

For the upper bound, a center $c$ draws $Z\sim\pi$ using its private coin in round $1$, encodes $Z$ as an $m_K$-bit string partitioned into $n=\lceil m_K/b\rceil$ packets, and executes Lemma~\ref{lem:pipeline-app} starting in round $2$. Every vertex receives all $n$ packets by round $1+(R+n-1)=R+n$ and immediately samples $X_v\sim p_v(\cdot\mid Z)$ using its private coin within that final local update, producing $p_{\rm bl}$ exactly with edge capacity at most $b\log2\le B$.
\end{proof}

\begin{table}[t]
\centering
\small
\setlength{\tabcolsep}{4.5pt}
\begin{tabular}{@{}ccccc@{}}
\toprule
$R$ & $Rn$ & $R+n-1$ & Thm.~6 LB ($\delta{=}0.05$) & $\max\{R,n\}$ \\
\midrule
$1$ & $8$ & $8$ & $7$ & $8$ \\
$2$ & $16$ & $9$ & $8$ & $8$ \\
$4$ & $32$ & $11$ & $10$ & $8$ \\
$8$ & $64$ & $15$ & $14$ & $8$ \\
$16$ & $128$ & $23$ & $22$ & $16$ \\
\bottomrule
\end{tabular}
\caption{Round counts across path radius $R$ at $m=32,b=4$ ($n=8$ packets, $B=4\log2$), matching Figure~1(b) of the main paper: non-pipelined broadcast ($Rn$), exact pipelining ($R+n-1$), Theorem~6's lower bound ($R+6$ at $\delta=0.05$), and $\max\{R,n\}$.}
\label{tab:radius-slice}
\end{table}

\section{Extensions and Architectural Instantiations}

Across a token partition $C=(A,\bar A)$, let one diffusion round execute $L$ score-network blocks followed by a token update, exchanging at most $q_{C,\ell}$ cross-cut packets of at most $b$ bits each in block $\ell$ plus an additional $g_C$-bit transcript for global masking, remasking, or routing decisions:
\begin{equation}
W_C=b\sum_{\ell=1}^{L}q_{C,\ell}+g_C.
\label{eq:transformer-transcript-app}
\end{equation}
Whenever packet identities, addresses, or ordering vary dynamically, their encoding is included in $W_C$; under a fixed schedule and packet layout, a key--value pair of head width $D$ quantized to $b_0$ bits per coordinate uses $b=2Db_0$ bits (or $2n_{\rm kv}Db_0$ bits across $n_{\rm kv}$ key/value heads per boundary token), while fixed model weights and positional embeddings are deterministic constants.

\begin{corollary}[Quantized sparse-attention diffusion rounds]
\label{cor:transformer-app}
If conditional on the $W_C$-bit cross-cut transcript both sides complete the score call and token update from local state using independent private randomness, then the round kernel satisfies
\begin{equation}
\capc_{A:\bar A}(K)\le2W_C\log2.
\label{eq:transformer-cap-app}
\end{equation}
Consequently, for an independently initialized sampler executing synchronous radius-one rounds with independent private coins on the full-round reachability graph $\mathcal H_{\rm round}$, if $\TV(q_N,p)\le\delta<1/2$, $W_C>0$, and $J_{p,\delta}(u,v)>0$ for $u\in A,v\in\bar A$, then
\begin{equation}
N\ge\left\lceil r_C^{\mathcal H_{\rm round}}(u,v)+
\frac{J_{p,\delta}(u,v)}{2W_C\log2}\right\rceil,
\label{eq:transformer-profile-app}
\end{equation}
with the factor $2$ omitted when the entire cross-cut transcript is one-way.
\end{corollary}

\begin{proof}
Concatenating all cross-cut packets and scheduler decisions in execution order produces a transcript $\Pi_C$ taking at most $2^{W_C}$ values, so $H_\mu(\Pi_C)\le W_C\log2$ for every $\mu$. Residual connections, token-wise MLPs, layer normalization, and independent token sampling act locally conditional on $\Pi_C$, so Proposition~\ref{prop:calculus-app} establishes Eq.~\eqref{eq:transformer-cap-app} (and the one-way refinement), and Theorem~\ref{thm:profile-app} on $\mathcal H_{\rm round}$ yields Eq.~\eqref{eq:transformer-profile-app}.
\end{proof}

\paragraph{Worked sparse-window and block-endpoint calculation.}
On $[d]=\{1,\ldots,256\}$ split into $A=\{1,\ldots,128\}$ and $\bar A=\{129,\ldots,256\}$, suppose each round executes $L=4$ bidirectional attention layers of window radius $w=8$ followed by a token-local update under a fixed unmasking schedule ($g_C=0$). One full round connects any pair of tokens within path distance $Lw=32$. Between the extreme endpoints $u=1$ and $v=256$, $\operatorname{dist}_{\rm path}(1,\bar A)=128$ and $\operatorname{dist}_{\rm path}(256,A)=128$, so $\operatorname{dist}_{\mathcal H_{\rm round}}(1,\bar A)=\operatorname{dist}_{\mathcal H_{\rm round}}(256,A)=\lceil128/32\rceil=4$ and $r_C^{\mathcal H_{\rm round}}(1,256)=3$; by contrast, adjacent boundary tokens $u=128,v=129$ lie at path distance $1$ from the opposite side and have $r_C^{\mathcal H_{\rm round}}(128,129)=0$. In each layer $\ell$, only the $w=8$ boundary tokens $\{121,\ldots,128\}\subseteq A$ and $\{129,\ldots,136\}\subseteq\bar A$ transmit key--value pairs across $C$, giving $q_{C,\ell}=2w=16$, $W_C=4\cdot16b=64b$, and $\capc_{A:\bar A}(K_t)\le128b\log2$ nats per round (admitting $B_C=128b\log2$).

Replacing single endpoints by length-$m_0$ blocks $U=\{1,\ldots,m_0\}\subseteq A$ and $W=\{257-m_0,\ldots,256\}\subseteq\bar A$ ($1\le m_0\le128$) places the closest block tokens $m_0$ and $257-m_0$ at path distance $129-m_0$ from the opposite side, so Corollary~\ref{cor:block-profile-app} gives
\[
r_C^{\mathcal H_{\rm round}}(U,W)
=\left\lceil\frac{129-m_0}{32}\right\rceil-1,
\]
trading reduced clearance as $m_0$ grows against multi-token shared payload $J_{p,\delta}(U,W)$. For example, choosing $m_0=32$ keeps $r_C^{\mathcal H_{\rm round}}(U,W)=\lceil97/32\rceil-1=3$ while permitting up to $32\log S$ nats of block mutual information; whenever the target law satisfies $J_{p,\delta}(U,W)>0$ and $b>0$, Corollary~\ref{cor:block-profile-app} yields $N\ge3+\lceil J_{p,\delta}(U,W)/(128b\log2)\rceil$.

Under grouped-query attention with $n_{\rm kv}$ key/value heads of width $D$ at $b_0$-bit precision, each boundary token per layer carries $2n_{\rm kv}Db_0$ key--value bits (e.g., $2\times4\times128\times16=16{,}384$ bits in BF16 or $4{,}096$ bits in INT4 for $n_{\rm kv}=4,D=128$). When attention is global across the active sequence or active denoising canvas, contiguous splits of the active region satisfy $r_C^{\mathcal H_{\rm round}}(U,W)=0$; any recurrent state or persistent key--value cache belongs to the local vertex state $Y_v^t$, whereas dynamic canvas-wide confidence or entropy selection enters $g_C$. Multi-round lower bounds then arise whenever block mutual information $J_{p,\delta}(U,W)$ across separated spans exceeds $2W_C\log2$ (or $W_C\log2$ for one-way transcripts).

\paragraph{Heterogeneous cuts, multi-cut bounds, and mixtures.}
Under heterogeneous edge budgets $B_e\ge\log2$ on a radius-$R$ tree $\mathcal T$, static telescoping across each edge gives $N\ge\max_e c_\delta(m)/B_e$, while truncating at a central diameter separator $e_\circ$ gives
\[
N\ge\left\lceil R-1+\frac{c_\delta(m)}{B_{e_\circ}}\right\rceil,
\]
matched up to heterogeneous bottlenecks by pipelining packets of size $b_{\min}=\min_e\lfloor B_e/\log2\rfloor$ in $R+\lceil m/b_{\min}\rceil-1$ rounds. More generally, for any finite collection $\mathcal A$ of partitions $c=(A_c,\bar A_c)$ of $[d]$ with per-round budgets $B_c\ge0$ and initial mutual information $I_0(c)$, setting $E_\delta=2\delta d\log S+3h_2(\delta)$ at TV error $\delta<1/2$ yields $NB_c+I_0(c)\ge I_p(X_{A_c};X_{\bar A_c})-E_\delta$ for every $c\in\mathcal A$ by Lemma~\ref{lem:mi-cont}; whenever $\mathcal A_+=\{c\in\mathcal A:B_c>0\}$ is nonempty,
\[
N\ge\max_{c\in\mathcal A_+}
\frac{\pos{I_p(X_{A_c};X_{\bar A_c})-E_\delta-I_0(c)}}{B_c}.
\]

On the constructive side, if $p$ is $\xi$-close in TV distance to a full-support depth-$h$ law $\widetilde p$, running Theorem~\ref{thm:layered-app} on $\widetilde p$ to reverse-KL error $2\varepsilon^2$ yields $\TV(q,\widetilde p)\le\varepsilon$ by Pinsker's inequality and hence $\TV(q,p)\le\varepsilon+\xi$. Similarly, for a mixture $p=\sum_{j=1}^{M_{\rm mix}}\omega_jp^{(j)}$ whose components share a depth-$h$ topological layering with minimum conditional mass $\alpha>0$ (or allow schedule selection after drawing $J\sim\omega$), broadcasting $J$ in one initial stage followed by $h$ bounded-rate component stages approximates $p$ to the same accuracy as Theorem~\ref{thm:layered-app} by convexity of KL and TV, whereas exact ancestral draws given $J$ sample $p$ exactly. By Proposition~\ref{prop:calculus-app}, revealing the input-independent index $J$ adds at most $H(J)\le\log M_{\rm mix}$ nats across any cut beyond the conditional component stages, plus graph propagation time under local routing.

\section{Separating Examples and Model Summary}

Canonical families illustrate how dependency depth, propagation radius, and cross-cut payload decouple:
\begin{itemize}
\item \textbf{Product targets.} Dependency depth is $h=1$ and cross-cut mutual information vanishes everywhere, yielding $O(1+\pos{\log(d/(\alpha\varepsilon))})$ bounded-rate rounds and trivial lower bounds.
\item \textbf{Global single-bit broadcast.} Copying a single fair bit $Z$ to all tokens gives $\log2$ nats across every cut regardless of sequence length: global broadcast finishes in one round, whereas synchronous forwarding on a radius-$R$ tree takes $R$ rounds from a pre-sampled center bit (or $R+1$ rounds if drawn in round one).
\item \textbf{Uniform parity.} Uniform even-parity strings on $\bits^d$ carry $\log2$ nats across every nontrivial cut, since the parity of $X_A$ fixes that of $X_{\bar A}$. Yet on a path of any length $d\ge3$, drawing independent fair bits $Z_1,\ldots,Z_{d-1}$ at vertices $1,\ldots,d-1$ (with $Z_0=Z_d=0$) and outputting $X_i=Z_{i-1}\oplus Z_i$ samples the uniform even-parity law exactly in one synchronous radius-one round using $\log2$ nats per edge. Cross-cut dependence here does not imply distant-endpoint dependence: for $d\ge3$ every proper subset of at most $d-1$ coordinates is mutually independent, so $I_p(X_u;X_v)=0$ and Theorem~\ref{thm:profile-app}'s hypothesis $J_{p,\delta}>0$ does not trigger on separated single-vertex endpoints (while full-half blocks $U=A,W=\bar A$ have $r_C(A,\bar A)=0$ and yield the tight bound $N\ge1$).
\item \textbf{Copy and typed Dyck.} Embedding $m=d/2$ independent shared bits yields DAG depth $h=2$ alongside $m\log2$ nats across the midpoint cut: unrestricted parallel reads finish in $O(1)$ phases, whereas a per-round budget $B=b\log2$ requires and is matched by $\lceil m/b\rceil$ rounds on a two-node link ($R=1$).
\end{itemize}

\paragraph{Compatibility across round regimes.}
On $\bits^{2m}$ split into $A=\{1,\ldots,m\}$ and $\bar A=\{m+1,\ldots,2m\}$, define the noisy copy law $p_\alpha$ by drawing $X_A\sim\operatorname{Unif}(\bits^m)$ and flipping each $X_i$ independently with fixed probability $\alpha\in(0,1/2)$ to form $X_{m+i}$. Because $p_\alpha$ factors over a two-layer DAG ($V_1=A,V_2=\bar A,k=1$) with minimum conditional mass $\alpha>0$, Theorem~\ref{thm:layered-app} reaches $\KL(q\Vert p_\alpha)\le\varepsilon$ from product noise in $O(1+\pos{\log(m/(\alpha\varepsilon))})$ bounded-rate rounds: phase~$1$ refreshes $A$ locally with zero midpoint cut capacity, whereas a unit-duration round in phase~$2$ reads parents across $(A,\bar A)$ in parallel with $\Theta(m)$ midpoint cut capacity. Since $I_{p_\alpha}(X_A;X_{\bar A})=m(\log2-h_2(\alpha))$, imposing $\capc_{A:\bar A}(K_t)\le B$ ($B>0$) from cut-independent initialization forces $N\ge m(\log2-h_2(\alpha))/B=\Omega(m/B)$ rounds for exact sampling (and $\Omega(m/B)$ rounds at fixed TV error $\delta<(\log2-h_2(\alpha))/(4\log2)$ by Lemma~\ref{lem:mi-cont}). At $\alpha=0$ ($P_{\rm copy}$), finite-horizon heat-bath phases leave unrefreshed bits with probability $e^{-T}>0$ and $\KL(q_T\Vert P_{\rm copy})=\infty$ from independent noise, so error is measured in TV, whereas Theorem~\ref{thm:joint-app} achieves $\TV(q_N,P_{\rm copy})=0$ in $\lceil m/b\rceil$ deterministic pipelined rounds on a two-node link ($R=1$).

In summary, Theorems~\ref{thm:layered-app}--\ref{thm:robust-app} establish bounded-rate CTMC upper bounds governed by DAG depth $h$ under exact or uniformly accurate conditionals, Theorem~\ref{thm:capacity-app} constrains general capacity-limited kernels via full-round mutual information, and Theorems~\ref{thm:profile-app}--\ref{thm:latent-app} combine full-round graph clearance with cut capacity for synchronous local protocols, achieving tight $\Theta(R+m/B)$ replication complexity ($B\ge\log2$) and, under exact sampling of high-entropy latents with negligible endpoint decoding loss, $\Theta(R+H_\pi(Z)/B)$ scaling on radius-$R$ trees.